\documentclass[10pt,twocolumn,letterpaper]{article}

\usepackage[pagenumbers]{cvpr} 

\usepackage{tikz}
\usetikzlibrary{arrows.meta}
\usepackage{graphicx}
\usepackage{xspace}
\usepackage{microtype}
\usepackage{float}
\usepackage{enumitem}
\usepackage{soul}
\definecolor{qhl}{HTML}{FBEFC9}
\definecolor{coingold}{HTML}{C9A227}
\definecolor{findbg}{HTML}{EAF6EC}
\definecolor{findborder}{HTML}{3C9A5F}
\newcommand{\finding}[1]{\par\vspace{0.4em}\noindent\fcolorbox{findborder}{findbg}{%
  \parbox{\dimexpr\columnwidth-2\fboxsep-2\fboxrule\relax}{\textbf{#1}}}\par\vspace{0.4em}}
\definecolor{otblue}{HTML}{0072B2}
\definecolor{otorange}{HTML}{E69F00}
\definecolor{otteal}{HTML}{009E73}
\definecolor{otpurple}{HTML}{CC79A7}
\definecolor{otgray}{HTML}{5A5A5A}

\colorlet{cLegible}{otblue}          
\colorlet{cSize}{otgray!45}          
\colorlet{cOurs}{otorange}           
\colorlet{cText}{otpurple}           
\colorlet{cRight}{otteal}            
\colorlet{cWrong}{otgray!70}         
\colorlet{cInk}{black!88}             
\colorlet{cRule}{otgray!30}          

\tikzset{
  ptline/.style={line width=0.6pt, line cap=round, line join=round},
  pticonline/.style={line width=0.7pt, line cap=round, line join=round},
  ptbox/.style={rounded corners=2.5pt, line width=0.6pt},
  ptarrow/.style={-{Stealth[length=3.2pt,width=3pt]}, line width=0.7pt, cInk!70},
  ptstep/.style={circle, inner sep=0.6pt, minimum size=9pt, fill=cInk, text=white, font=\bfseries\scriptsize},
}

\DeclareRobustCommand{\pmQA}{\tikz[baseline=-0.6ex]\fill[cLegible] (0,0) circle (1.5pt);}
\DeclareRobustCommand{\pmQB}{\tikz[baseline=-0.6ex]\fill[cLegible] (-1.35pt,-1.35pt) rectangle (1.35pt,1.35pt);}
\DeclareRobustCommand{\pmPO}{\tikz[baseline=-0.6ex]\fill[cLegible] (0,1.9pt) -- (-1.7pt,-1.1pt) -- (1.7pt,-1.1pt) -- cycle;}
\DeclareRobustCommand{\pmDS}{\tikz[baseline=-0.6ex]\fill[cLegible] (0,2pt) -- (1.45pt,0) -- (0,-2pt) -- (-1.45pt,0) -- cycle;}
\newcommand{\ginibars}[2]{\tikz[baseline=0.2ex]{\fill[cSize] (0,0.13) rectangle ({#1*1.8},0.25);
  \fill[cLegible] (0,0) rectangle ({#2*1.8},0.12);}}
\newcommand{\ratioscale}[3]{\tikz[baseline=-0.6ex, x=4.3cm]{%
  \draw[cRule, line width=0.4pt] (0.9,0) -- (1.25,0);
  \draw[cInk, line width=0.4pt] (1,-0.06) -- (1,0.06);
  \if\relax\detokenize{#3}\relax\else\draw[cOurs, line width=1.1pt] (#3,-0.07) -- (#3,0.07);\fi
  \if\relax\detokenize{#2}\relax\else\fill[cLegible] (#2,1.9pt) -- ++(-1.7pt,-3pt) -- ++(3.4pt,0) -- cycle;\fi
  \if\relax\detokenize{#1}\relax\else\fill[cLegible] (#1,0) circle (1.5pt);\fi}}
\newcommand{\ratioaxis}{\tikz[baseline=(c.base), x=4.3cm]{%
  \node[font=\scriptsize, inner sep=0pt, anchor=base west] at (0.9,0) {0.9};
  \node[font=\scriptsize, inner sep=0pt, anchor=base] (c) at (1,0) {1};
  \node[font=\scriptsize, inner sep=0pt, anchor=base east] at (1.25,0) {1.25};}}

\newcommand{\VTPMaxDS}{3.7}

\newcommand{\GiniRatioMin}{2.6}
\newcommand{\GiniRatioMax}{3.3}

\newcommand{\CheapEqMin}{7}
\newcommand{\CheapEqMax}{9}
\newcommand{\CheapRelMax}{1}

\newcommand{\PsixRatio}{1.08}

\newcommand{\SameTokRatio}{1.07}

\newcommand{\SclGiniRel}{0.53}

\newcommand{\RepDGMin}{0.15}
\newcommand{\RepDGMax}{0.24}

\newcommand{\RepPsix}{1.10}

\newcommand{\RepRetestMin}{0.98}

\newcommand{\KanaThetaQA}{1.21}

\newcommand{\KanaThetaPO}{1.13}

\newcommand{\PairN}{16}

\newcommand{\CrutchRhoMin}{0.38}
\newcommand{\CrutchRhoMax}{0.80}
\newcommand{\CrutchRiseMin}{90}
\newcommand{\CrutchRiseMax}{100}

\newcommand{\QaPenNQA}{7}
\newcommand{\QaNQA}{21}

\newcommand{\QaPenNQB}{11}
\newcommand{\QaNQB}{23}

\newcommand{\MaxminLevelQA}{9}

\newcommand{\MaxminLevelPO}{4}

\newcommand{\HitalphazeroQA}{32}

\newcommand{\HitalphazeroPO}{40}

\newcommand{\SelGistMaxQBFast}{0.06}

\newcommand{\PromptMin}{0.98}
\newcommand{\PromptMax}{1.07}

\newcommand{\GeoBaseMax}{0.25}

\newcommand{\GeoKaoneSixteen}{0.94}

\newcommand{\KaoneMinutes}{12}
\newcommand{\RhoTTPMin}{0.54}
\newcommand{\RhoTTPMax}{0.71}

\newcommand{\VTPTopMax}{12}

\newcommand{\GainLegNatMin}{5}
\newcommand{\GainLegNatMax}{13}

\newcommand{\GainLegDS}{27}
\newcommand{\GainNDS}{28}

\newcommand{\GuessReadQA}{33}
\newcommand{\GuessUnreadQA}{6}
\newcommand{\GuessWordsQA}{63}
\newcommand{\GuessWordsRefQA}{70}
\newcommand{\GuessWordsShufQA}{6}
\newcommand{\GuessWordsQB}{55}
\newcommand{\GuessWordsRefQB}{71}
\newcommand{\GuessWordsShufQB}{10}
\newcommand{\CapEnQA}{22}
\newcommand{\CapMedQA}{6.1}
\newcommand{\CapMinQA}{1.5}

\newcommand{\CapMinLang}{Tamil}

\newcommand{\GeoVisSixteen}{0.90}

\newcommand{\GeoLlmSixteen}{0.74}

\newcommand{\LoraVisParams}{11}
\newcommand{\LoraLlmParams}{40}
\newcommand{\LoraBothParams}{52}

\newcommand{\DoseFiveHundredCeil}{0.98}
\newcommand{\DoseFiveHundredTheta}{11.1}

\newcommand{\DoseKafourTheta}{7.8}

\newcommand{\DoseKafourThetaEn}{1.5}
\newcommand{\RobustMaxPct}{16}
\newcommand{\InternRatio}{1.21}
\newcommand{\InternRatioLo}{1.10}
\newcommand{\InternRatioHi}{1.31}
\newcommand{\InternN}{15}
\newcommand{\InternRead}{15}
\newcommand{\InternLost}{7}
\newcommand{\InternThreeN}{13}
\newcommand{\InternOtherN}{14}
\newcommand{\InternGiniEq}{0.00}
\newcommand{\InternGiniRel}{0.10}
\newcommand{\InternTruncMax}{0.13}
\newcommand{\QaUndGl}{5}

\newcommand{\QaTxtUndGl}{24}
\newcommand{\QaGiniEqGl}{0.12}
\newcommand{\QaGiniRelGl}{0.28}

\newcommand{\QaCheapEqGl}{3}

\newcommand{\QaUndQA}{10}

\newcommand{\QaGiniEqQA}{0.11}
\newcommand{\QaGiniRelQA}{0.35}

\newcommand{\QaUndQB}{11}

\newcommand{\QaGiniEqQB}{0.10}
\newcommand{\QaGiniRelQB}{0.32}

\newcommand{\LkHitMin}{88}
\newcommand{\LkHitMax}{97}
\newcommand{\LkHitSafeMin}{94}
\newcommand{\LkHitSafeMax}{95}
\newcommand{\LkHitEnMin}{3}
\newcommand{\LkHitEnMax}{38}

\newcommand{\IdealPages}{1,146}

\newcommand{\IdealMin}{2.3}
\newcommand{\IdealMax}{3.7}
\newcommand{\IdealMinLang}{Sinhala (Latin)}
\newcommand{\IdealMaxLang}{Chinese (Trad.)}

\newcommand{\IdealTaxMax}{2.16}
\newcommand{\IdealCeilMin}{0.98}
\newcommand{\IdealNatShufMax}{0.05}
\newcommand{\IdealMfDev}{8}
\newcommand{\IdealNatShufMed}{0.001}
\newcommand{\ModelSninetyMin}{6}
\newcommand{\ModelSninetyMax}{29}
\newcommand{\IdealRhoC}{0.51}
\newcommand{\IdealPC}{0.004}
\newcommand{\IdealModelsRhoC}{0.16}

\newcommand{\IdealREnQA}{2.9}

\newcommand{\IdealRhoFamQA}{\ensuremath{-}0.65}

\newcommand{\IdealRhoFamQB}{\ensuremath{-}0.47}

\newcommand{\IdealRhoFamPO}{\ensuremath{-}0.27}

\newcommand{\IdealRhoFamDS}{\ensuremath{-}0.63}

\newcommand{\IdealRMin}{2.3}
\newcommand{\IdealRMax}{11.6}
\newcommand{\IdealREnMin}{2.6}
\newcommand{\IdealREnMax}{3.4}
\newcommand{\IdealRhoFamMin}{\ensuremath{-}0.65}
\newcommand{\IdealRhoFamMax}{\ensuremath{-}0.27}
\newcommand{\IdealShareMin}{86}
\newcommand{\IdealShareMax}{91}
\newcommand{\IdealShareScriptMax}{22}
\newcommand{\IdealCapEn}{179}
\newcommand{\IdealCapMed}{116}
\newcommand{\IdealGeo}{2.4}

\newcommand{\IdealGeoROneTwentyFive}{7.0}

\newcommand{\IdealGeoRKafour}{4.8}

\def\TzCrel{3.64}

\definecolor{tokred}{HTML}{C0392B}      
\definecolor{sizeblue}{HTML}{1F5FA8}    
\definecolor{areagreen}{HTML}{2E7D4F}   
\definecolor{modelpurple}{HTML}{7B4FA0} 
\newcommand{\tok}[1]{\textcolor{tokred}{#1}}
\newcommand{\sz}[1]{\textcolor{sizeblue}{#1}}
\newcommand{\ar}[1]{\textcolor{areagreen}{#1}}
\newcommand{\mdl}[1]{\textcolor{modelpurple}{#1}}

\newcommand{\sninety}{s_{90}}
\newcommand{\sfloor}[1]{s^{\ast}_{90,#1}}
\newcommand{\VTP}{\mathrm{VTP}}
\newcommand{\TTP}{\mathrm{TTP}}
\newcommand{\px}{\,px/em\xspace}
\newcommand{\taxicon}{\raisebox{-0.15em}{\includegraphics[height=0.95em]{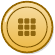}}}
\newcommand{\ptax}{\mathord{\raisebox{-0.12em}{\includegraphics[height=0.9em]{figs/title_icon.pdf}}}}

\definecolor{cvprblue}{rgb}{0.21,0.49,0.74}
\usepackage[pagebackref,breaklinks,colorlinks,allcolors=cvprblue]{hyperref}

\def\confName{CVPR}
\def\confYear{2027}

\title{\texorpdfstring{\raisebox{-0.2em}{\includegraphics[height=1.15em]{figs/title_icon.pdf}}\hspace{0.25em}}{}%
  The Pixel Tax for Vision-Language Models}

\author{%
  Xujun Che\textsuperscript{1}\quad
  Rajatsubhra Chakraborty\textsuperscript{1}\quad
  Ritabrata Chakraborty\textsuperscript{2}\quad
  Shuhan Yuan\textsuperscript{3}\quad
  Depeng Xu\textsuperscript{1}\\[0.3em]
  {\normalsize \textsuperscript{1}University of North Carolina at Charlotte\quad
  \textsuperscript{2}University of Virginia\quad
  \textsuperscript{3}Utah State University}\\[0.2em]
  {\small\ttfamily \{xche, rchakra6, dxu7\}@charlotte.edu\quad zwf5qa@virginia.edu\quad shuhan.yuan@usu.edu}%
}

\begin{document}

\twocolumn[{%
\renewcommand\twocolumn[1][]{#1}%
\maketitle
\begin{center}
  \captionsetup{type=figure}
  \includegraphics[width=0.85\textwidth]{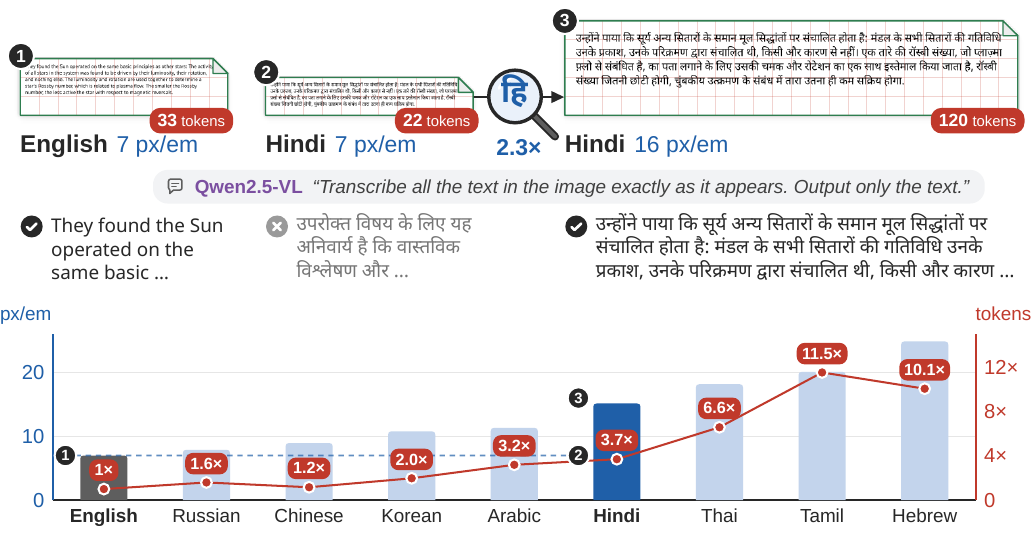}
  \vspace{-0.5em}
  \captionof{figure}{\textbf{Equal size is not equal cost.}
    One passage in English and Hindi, drawn so that area is proportional to visual tokens, with the transcription of
    Qwen2.5-VL below each page.
    At 7\px{} the model reads the English page but writes fluent Hindi that is not on the page.
    Hindi becomes legible at 16\px, where this page costs \TzCrel{} times as much as English.
    Bottom, the legibility size of each language (bar height) and its cost relative to English at that size (label).}
  \label{fig:teaser}
\end{center}%
\vspace{0.5em}
}]
\begin{abstract}
Vision-language models can read text from pixels, and rendering text as images is now used both to compress long
contexts and to sidestep tokenizers that charge some languages more than others.
But what does it cost a model to read a given script?
We price each language at its legibility size, the font size at which the model reaches 90\% of the accuracy it can
attain, measured with psychometric curves for four models and 30 language variants in 21 scripts.
Priced this way, pixels are far more unequal than they look at a fixed font size: for the models whose cost grows with
page area, inequality across languages grows \GiniRatioMin--\GiniRatioMax-fold, and almost every script that seems cheaper
than English becomes more expensive.
The size a script needs is not set by how complex its glyphs are.
It is set by how much of the script the model has seen: a few hundred rendered pages make an unreadable script legible,
and adapting the vision encoder alone does almost as much as adapting the whole model.
An ideal reader that knows the glyphs but no words reads every script at \IdealMax{} pixels per em or less, while the
models need \ModelSninetyMin{} to \ModelSninetyMax.
The same curves tell us how to pay less.
Three small probes per language read nearly as many languages well as one safe size for all, with a third to half of its
tokens, and a forgetting schedule that shrinks personal data faster than the text around it erases phone numbers in
every script we tested.
For these models, legibility is learned, not seen.
\end{abstract}


\section{Introduction}
\label{sec:intro}

\begin{flushright}
  \begin{minipage}{0.92\columnwidth}
    \small\itshape
    ``The real price of every thing, what every thing really costs to the man who wants to acquire it, is the toil and
    trouble of acquiring it.''
    \par\vspace{0.2em}\upshape\hfill Adam Smith, \emph{The Wealth of Nations}, 1776
  \end{minipage}
\end{flushright}

Text is increasingly read as pixels.
Rendering a long context as an image compresses it two- to tenfold~\cite{wei2025deepseekocr, cheng2025glyph,
xing2025vist, li2025textorpixels}, and reading rendered text sidesteps subword tokenizers, which split some languages
into many more tokens than others~\cite{petrov2023tokenizers, ahia2023allcost}.
Pixels have therefore been proposed as a fairer encoding, with the largest savings reported for low-resource
languages~\cite{xing2025seetok}.
These savings are measured in English, or at a font size chosen for English, and assume that a page a model can read in
one script is a page it can read in any other.
It is not.
At 7\px, Qwen2.5-VL reads an English page almost without error (\Cref{fig:teaser}).
The same passage in Hindi at the same size is smaller and costs fewer tokens, but the model cannot read it and instead
writes fluent Hindi that is not on the page.
Only at 2.3 times the size does the model read Hindi, and the page then costs \TzCrel{} times as much as the English one.
A compression ratio taken at one size compares pages a model can read with pages it cannot.

We take the remedy from the psychophysics of reading, which defines the smallest print size at which reading is
fluent~\cite{legge1985psychophysics, mansfield1996font, legge2011printsize}.
For each model and language we fit a psychometric curve to transcription accuracy across font sizes and read off the
\emph{legibility size} $\sninety$, where accuracy has risen 90\% of the way from the guess rate to the ceiling.
We call the cost of a language at this size, relative to English, its \taxicon\,\emph{pixel tax}.
Priced this way, reading from pixels is far less equal than it looks.
For the models whose cost grows with page area, inequality across languages grows \GiniRatioMin--\GiniRatioMax-fold,
nearly every script that looks cheaper than English becomes more expensive, and the languages that tokenizers overcharge
are overcharged by pixels as well.
The tax is not set by the complexity of a script's glyphs, which governs how humans identify
letters~\cite{pelli2006feature}, but by how much of the script the model has seen.
In Smith's sense, the real price of a script is what it costs the model to acquire it.
Our contributions are threefold.
\begin{enumerate}[leftmargin=*, itemsep=2pt, topsep=2pt]
  \item We adapt psychometric-function fitting to vision-language models and use it to price 30 language variants
    in 21 scripts for four models at matched legibility, showing that the pixel tax tracks the tokenizer's and
    persists in comprehension.
  \item We show through controlled manipulations, fine-tuning and an ideal reader that the tax is epistemic: it follows
    how much of a script a model has seen rather than how complex its glyphs are, the pixels alone support far smaller
    sizes, and most of what is learned resides in the vision encoder.
  \item We show how the curves lower the cost, by sizing each language from three probes and by forgetting
    personal data before the text around it in every script we tested.
\end{enumerate}

\section{Related Work}
\label{sec:related}

\paragraph{Reading text from pixels.}
Reading text directly from images is an established idea in document understanding~\cite{kim2022donut,
lee2023pix2struct}, and pixel language models go further, replacing or supplementing the vocabulary with rendered
text~\cite{rust2023pixel, tschannen2023clippo, salesky2023multilingual, lotz2023rendering, kesen2025pixelm4,
lotz2025fallback}.
More recently, rendering has become a way to compress long contexts for vision-language models:
DeepSeek-OCR~\cite{wei2025deepseekocr}, Glyph~\cite{cheng2025glyph} and others~\cite{xing2025vist, li2025textorpixels}
report savings of two to ten times in tokens, and reading rendered text has been proposed in place of subword
tokenization~\cite{xing2025seetok}.
Follow-up work asks whether the visual route really helps~\cite{lee2025autoencoding, liang2026crutch}, how much a visual
token can hold~\cite{zhuang2026visiontoken}, and how fidelity and font size trade against compression~\cite{tu2026fico}.
One font size serves every language, chosen as the smallest that keeps errors low~\cite{zhong2026focusvtc} or by a
search over rendering settings~\cite{cheng2025glyph}; we price each language at its legibility size.

\paragraph{The cost of a language.}
That some languages cost more is well documented for text: subword tokenizers encode the same content in many more
tokens for some languages than for others~\cite{petrov2023tokenizers, ahia2023allcost}, languages split into more
tokens per word are answered less accurately~\cite{lundin2025tokentax}, and tokenizers can be trained to narrow the
gap~\cite{foroutan2025parity}.
Pixels avoid the vocabulary altogether, and comparisons of tokens, bytes and pixels under controlled content find that
no encoding dominates~\cite{ziegler2026rate}.
We measure the visual counterpart of the token premium and find that it tracks the tokenizer's.

\paragraph{Many scripts, few readers.}
Benchmarks of text in images now span about ten languages each~\cite{yang2024ccocr, tang2024mtvqa, gao2025ocrrl}, and
one of them records, for each language, the font size at which a model first misreads a line as the text
shrinks~\cite{gao2025ocrrl}.
Across more than a hundred scripts, OCR quality broadly follows how well pretraining covers a
script~\cite{kargaran2026glotocr}, and models answer differently when the same content arrives as an image rather
than as text~\cite{vansprang2026rest}.
We turn the size a language needs into a price, and test the role of exposure causally.

\paragraph{Psychophysics of reading.}
Human reading speed rises with print size up to a critical size and stays roughly constant above it, until print becomes
very large~\cite{legge1985psychophysics, mansfield1996font, legge2011printsize}, and reading is comfortable only with a
reserve above the acuity limit~\cite{whittaker1993acuity}.
Letter identification becomes less efficient as perimetric complexity grows, and a new alphabet is learned within a few
thousand trials~\cite{pelli2006feature}; complex Chinese characters need larger sizes~\cite{zhang2007chinese}.
We borrow the psychometric methods of this literature~\cite{wichmann2001psychometric, schutt2016painfree}, much as earlier
work compared humans and networks psychophysically in object recognition~\cite{geirhos2018generalisation}, and find
that for the models complexity plays no role and experience decides.


\section{The Pixel Tax}
\label{sec:method}

A vision-language model pays for a page in visual tokens, and the number of tokens depends on how large the text is
drawn.
Two languages can therefore be compared fairly only at sizes where the model reads both.
We define the pixel tax of a language as the tokens a model spends to read that language at the smallest size it reads
well, relative to English.
Throughout, we color \tok{tokens} red, \sz{font sizes} blue, text \ar{area} green, and \mdl{model} properties
purple.
\paragraph{From pixels to tokens.}
\label{sec:cost}
A model whose visual tokens each cover $\mdl{P}\times\mdl{P}$ pixels reads a page of width $w$ and height $h$ as
\begin{equation}
  \tok{T} = \left\lceil \frac{w}{\mdl{P}} \right\rceil \left\lceil \frac{h}{\mdl{P}} \right\rceil
  \label{eq:tokens}
\end{equation}
tokens.
We measure font size $\sz{s}$ in pixels per em (\px), the height in pixels of the square in which a font draws its
glyphs. Web browsers set body text at 16\px{} by default.
Because we render each page once and downsample it, the page scales exactly with its font size, $w = \sz{s}\,w_1$ and
$h = \sz{s}\,h_1$, where $w_1$ and $h_1$ are its dimensions at 1\px.
The area $\ar{\kappa} = w_1 h_1$ depends on the language and the content but not on the size.
Up to rounding, a page therefore costs
\begin{equation}
  \tok{T}(\sz{s}) = \frac{\ar{\kappa}\,\sz{s}^2}{\mdl{P}^2}
  \label{eq:cost}
\end{equation}
tokens.
Three things set the price of a page.
The language sets how much area its text covers, the model sets how many pixels a token holds, and legibility sets how
large the text must be.
Cost grows with the square of the size, so doubling the size of a page quadruples its price.
This holds for models that encode an image at its native resolution~\cite{wang2024qwen2vl}.
Other models read square canvases with a fixed number of tokens, and for them $\tok{T}(\sz{s})$ is the token count of
the smallest canvas that holds the page, a step function of size.
In all experiments we count tokens exactly with \Cref{eq:tokens}.

\subsection{The legibility size}
\label{sec:s90}

\begin{figure}[t]
  \centering
  \includegraphics[width=\columnwidth]{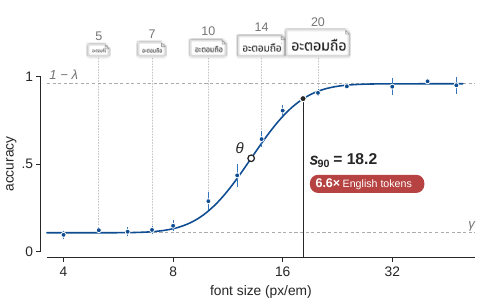}
  \caption{\textbf{Measuring a legibility size.}
    Accuracy rises with font size along a psychometric curve.
    The legibility size $\sz{s_{90}}$ is where it has risen 90\% of the way from the guess rate to the ceiling.
    Thai, Qwen2.5-VL; means of 40 passages with 95\% intervals.}
  \label{fig:protocol}
\end{figure}

To read a page, a model must recover its graphemes.
We measure how well it does so by transcription accuracy $A(\sz{s})$, one minus the character error rate over grapheme
clusters.
As the font size grows, accuracy rises from a guess rate to a ceiling along an S-shaped curve.
We model this curve as a psychometric function, a cumulative Gaussian in $\ln \sz{s}$,
\begin{equation}
  A(\sz{s}) = \gamma + (1-\gamma-\lambda)\,\Phi\!\left(\frac{\ln \sz{s} - \ln\sz{\theta}}{\sigma}\right),
  \label{eq:psychometric}
\end{equation}
with guess rate $\gamma$, lapse rate $\lambda$, threshold $\sz{\theta}$ and slope $\sigma$.
The guess rate is what the model gets right without reading the page.
The lapse rate is what it still gets wrong at any size.
From the fitted curve we read off the \emph{legibility size}
\begin{equation}
  \sz{s_{90}} = \sz{\theta}\,\exp\!\big(\sigma\,\Phi^{-1}(0.9)\big),
  \label{eq:s90}
\end{equation}
the size at which accuracy has risen 90\% of the way from the guess rate to the ceiling (\Cref{fig:protocol}).
It is the machine counterpart of the critical print size of a human reader~\cite{mansfield1996font}.
We call a language readable for a model if accuracy at the largest size reaches 0.5 and $\sz{s_{90}}$ lies within the
tested range.

\subsection{The price at equal legibility}
\label{sec:price}

The pixel tax of language $\ell$ is the number of tokens a model spends to read it at its legibility size, relative to
English.
By \Cref{eq:cost},
\begin{equation}
  \ptax_\ell
  = \frac{\tok{T}_\ell(\sz{s_{90,\ell}})}{\tok{T}_{\text{en}}(\sz{s_{90,\text{en}}})}
  = \frac{\ar{\kappa_\ell}}{\ar{\kappa_{\text{en}}}}
    \left(\frac{\sz{s_{90,\ell}}}{\sz{s_{90,\text{en}}}}\right)^{\!2} .
  \label{eq:vtp}
\end{equation}
The patch size $\mdl{P}$ cancels, so the tax compares languages within one model whatever its token size.
At equal size the same ratio is only $\ar{\kappa_\ell}/\ar{\kappa_{\text{en}}}$, which is what compression ratios
report.
The two prices differ by the squared ratio of legibility sizes, so a language that must be read at twice the size of
English pays four times as much for the same content.
For comparison with text, the text-token premium
$\TTP_\ell = \tok{N^{\text{text}}_\ell}/\tok{N^{\text{text}}_{\text{en}}}$ is the same ratio for the number of tokens
the model's own tokenizer assigns to the passage~\cite{petrov2023tokenizers}.
We summarize inequality across languages with the Gini coefficient~\cite{foroutan2025parity}.

\subsection{What data can and cannot remove}
\label{sec:decomp}

A large legibility size has two possible causes.
The pixels may not carry enough information to tell the graphemes apart, or the model may not have learned the script
well enough to use the information they carry.
The first cause would hold for any reader. The second can be removed with data.
We separate them with an ideal reader, a recognizer trained on abundant rendered text of one script whose graphemes
are shuffled, so that it knows every glyph but no word and identifies each grapheme from the pixels alone.
Its legibility size $\sz{\sfloor{\ell}}$ is the aleatoric floor of script $\ell$, and the ratio
$\mdl{r_\ell} = \sz{s_{90,\ell}}/\sz{\sfloor{\ell}}$ is the epistemic excess of the model.
\Cref{eq:vtp} then factors as
\begin{equation}
  \ptax_\ell =
  \underbrace{\frac{\ar{\kappa_\ell}}{\ar{\kappa_{\text{en}}}}
  \left(\frac{\sz{\sfloor{\ell}}}{\sz{\sfloor{\text{en}}}}\right)^{\!2}}_{\text{script}}
  \underbrace{\left(\frac{\mdl{r_\ell}}{\mdl{r_{\text{en}}}}\right)^{\!2}}_{\text{model}} .
  \label{eq:decomp}
\end{equation}
The first factor is set by the script and the renderer, and the second by the model and what it has seen.
Because the ideal reader knows nothing of the language, a model that knows the language well can read below the floor,
and $\mdl{r_\ell}$ can fall below 1.

\subsection{Rendering policies}
\label{sec:rules}

A legibility curve predicts how well a model will read a language at any size.
A system that renders text can use this prediction in two ways, to choose a size before the model reads a page and to
choose how fast stored pages shrink.

\paragraph{Probe-based sizing.}
A system must fix a font size before the model reads the page.
One size for all languages fails either way.
The English legibility size leaves many languages unread, and a size large enough for every readable language spends
the tokens of the hardest one on all of them.
A full curve per language avoids both but needs hundreds of readings.
Probe-based sizing estimates the curve from three probes of 20 passages each.
A probe at 40\px{} measures the ceiling, one at 10\px{} places the threshold above or below it, and a third at 6 or
16\px{} brackets it.
With slope and guess rate fixed to values typical of the model, the two lower probes determine the threshold.
The page is then rendered where the fitted curve reaches 95\% of the ceiling, a margin above the 85\% we require, much
as human readers read best with a reserve above their acuity limit~\cite{whittaker1993acuity}.

\paragraph{Legibility-aware forgetting.}
Long contexts can be stored as rendered pages that shrink as they age, so that old context costs fewer tokens and
gradually fades~\cite{wei2025deepseekocr}.
How fast a page fades depends on its script.
A geometric schedule shrinks every page by the same factor each round, so scripts with large legibility sizes fade
first.
A script-fair schedule moves each language down its own legibility curve, keeping its predicted accuracy equal to that
of English.
A privacy-first schedule shrinks personal data, such as a contact line, faster than the text around it.

We ask three research questions, which \Cref{sec:results} answers in turn.

\vspace{0.3em}
\noindent\colorbox{qhl}{\parbox{\dimexpr\columnwidth-2\fboxsep\relax}{%
  \begin{enumerate}[label=\textbf{RQ\arabic*.}, leftmargin=*, itemsep=1pt, topsep=1pt]
    \item \ul{How unequal is reading from pixels once every language must be legible?}
    \item \ul{What determines the size a script needs?}
    \item \ul{Can knowing this size lower what a system pays?}
  \end{enumerate}}}
\vspace{0.1em}

\section{Experimental Setup}
\label{sec:setup}

\paragraph{Data and rendering.}
Every page holds one passage of Belebele~\cite{bandarkar2024belebele}, whose passages translate the same FLORES-200
articles~\cite{nllb2022}, in 30 language variants and 21 scripts.
The audit reads 40 passages per variant, and 40 further passages repeat it and evaluate probe-based sizing, together
with 20 extended variants, six in scripts unseen during design.
Chromium lays out each passage in the Noto font of its script, rendered once at 48\px{} and reduced with a box filter to
fourteen sizes between 4 and 48\px, so the page scales exactly as \Cref{eq:cost} assumes.
Exposure pages are rendered Georgian, Armenian and English Wikipedia paragraphs that share no six-word sequence with a
test passage.
Rendering variants, controls and memory pages are detailed in Sec.~S1 and Tab.~S1.

\paragraph{Models.}
Qwen2.5-VL-7B~\cite{bai2025qwen25vl} and PaddleOCR-VL~\cite{cui2025paddleocrvl} use tokens of $\mdl{P}=28$ pixels and
Qwen3-VL-8B~\cite{bai2025qwen3vl} of $\mdl{P}=32$, all at native resolution.
DeepSeek-OCR~\cite{wei2025deepseekocr} reads fixed canvases, which hold our pages up to 24\px.
Qwen2.5-VL-32B tests scale, InternVL3.5~\cite{wang2025internvl35} tests a different encoder at the same $\mdl{P}$, and
Glyph~\cite{cheng2025glyph} tests training on rendered text (Tab.~S2).

\paragraph{Metrics and implementation.}
Accuracy is one minus the grapheme edit distance divided by the reference length, ignoring whitespace.
We fit \Cref{eq:psychometric} by maximum likelihood~\cite{wichmann2001psychometric} and obtain 95\% intervals from 1,000
resamples of passages~\cite{efron1993bootstrap}, shared across languages and models.
A language is read well at a size if accuracy reaches 85\% of its ceiling.
Models decode greedily in vLLM~\cite{kwon2023vllm}, and exposure uses one epoch of LoRA~\cite{hu2022lora} on
Qwen2.5-VL-7B.
Comprehension, complexity measures, schedules, hyperparameters and compute are in Sec.~S2 to S12.

\paragraph{Ideal reader.}
For each language, a convolutional and recurrent recognizer is trained with CTC on single lines cut from the same
rendered pages at 1.5 to 12\px{}, \IdealPages{} pages of 382 further passages with their graphemes shuffled.
It reads the audit's passages and is fitted like the models (Sec.~S8).
\section{Results and Discussion}
\label{sec:results}

\subsection{RQ1. Equal size is not equal cost}
\label{sec:tax}

\begin{figure*}[t]
  \centering
  \includegraphics[width=\textwidth]{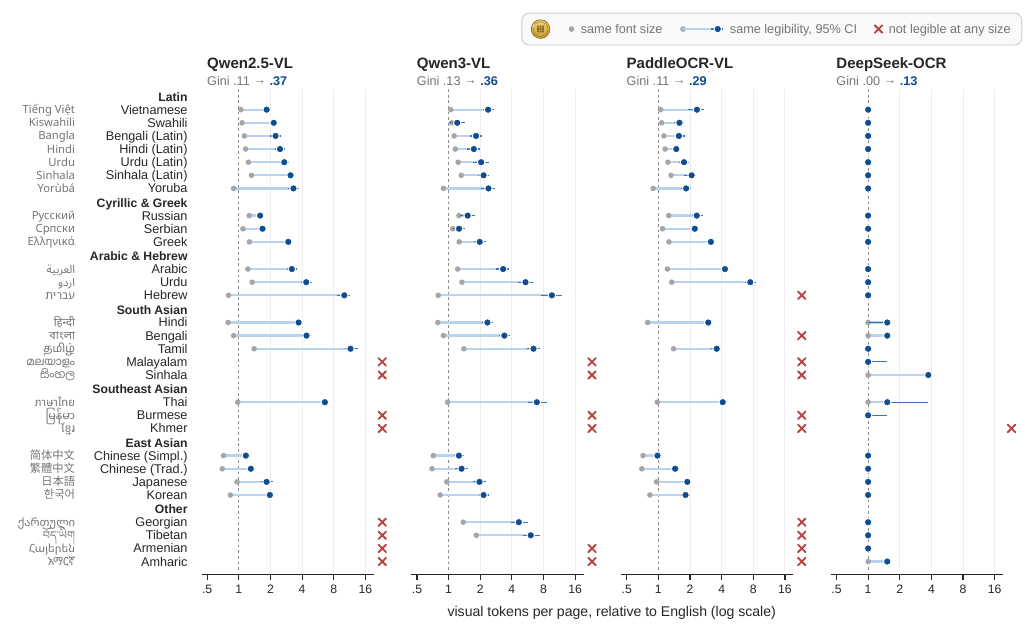}
  \caption{\textbf{What each language pays to be read.}
    At equal size, most languages cost about as much as English, and exactly as much under DeepSeek-OCR.
    At equal legibility, they cost up to \VTPTopMax{} times as much, and some cannot be read at any size.
    Error bars show 95\% intervals. The right panel shows inequality across the readable languages.}
  \label{fig:audit}
\end{figure*}

\paragraph{Legibility, not area, sets the price.}
\Cref{fig:audit} prices every language for all four models, and \Cref{tab:audit} summarizes the audit; every curve and price is in Sec.~S2.
Some languages cannot be read at any size. No model reads Khmer, and each fails on one to ten of the 30 variants.
For the rest, the price at equal size says little about the price at equal legibility.
At equal size most languages cover about the same area $\ar{\kappa}$ as English, and the grey ticks stay near 1.
At equal legibility the squared ratio of sizes in \Cref{eq:vtp} spreads them out, the pixel tax $\ptax_\ell$ reaches
\VTPTopMax, and the Gini coefficient grows \GiniRatioMin--\GiniRatioMax-fold for the three models priced by area.
Of the \CheapEqMin--\CheapEqMax{} languages per model that cost fewer \tok{tokens} than English at equal size, at most
\CheapRelMax{} still does at equal legibility.
DeepSeek-OCR charges every language the same at equal size, but at equal legibility larger sizes land on larger canvases
and pay up to \VTPMaxDS{} times as much.

\begin{table}[t]
  \centering\footnotesize\setlength{\tabcolsep}{3.6pt}
  \caption{\textbf{Inequality grows when languages are priced at equal legibility.}
    Gini coefficients across the readable variants, at equal size (grey) and at equal legibility (blue).}
  \label{tab:audit}
\begin{tabular}{@{}l c l l@{}}
\toprule
 & Readable & Gini across languages & Most expensive \\
Model & variants & size $\to$ legibility & (vs.\ English) \\
\midrule
\pmQA\,Qwen2.5-VL & 22/30 & \ginibars{0.113}{0.367}\ 0.11\,$\to$\,\textbf{0.37} & 11.5$\times$\ Tamil \\
\pmQB\,Qwen3-VL & 24/30 & \ginibars{0.130}{0.357}\ 0.13\,$\to$\,\textbf{0.36} & 9.6$\times$\ Hebrew \\
\pmPO\,PaddleOCR-VL & 20/30 & \ginibars{0.109}{0.286}\ 0.11\,$\to$\,\textbf{0.29} & 7.5$\times$\ Urdu \\
\pmDS\,DeepSeek-OCR & 29/30 & \ginibars{0.000}{0.127}\ 0.00\,$\to$\,\textbf{0.13} & 3.7$\times$\ Sinhala \\
\bottomrule
\end{tabular}

\end{table}

\begin{figure}[t]
  \centering
  \includegraphics[width=\columnwidth]{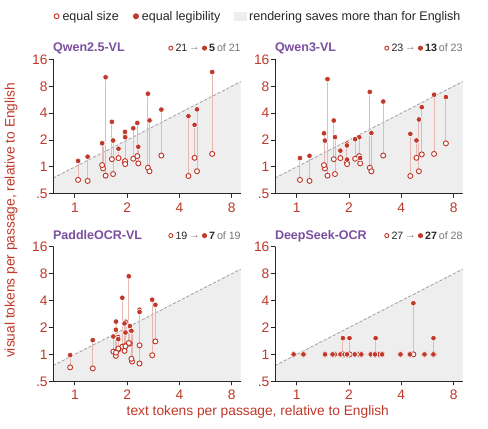}
  \caption{\textbf{Rendering favours other languages over English only at equal size.}
    Each line joins a language at equal size and at equal legibility.
    The counts give the languages in the shaded region, at equal size $\to$ at equal legibility.}
  \label{fig:gain}
\end{figure}

\paragraph{Pixels inherit the tokenizer's tax.}
At equal size, rendering saves more for nearly every language than for English (\Cref{fig:gain}).
At equal legibility the advantage survives for only \GainLegNatMin--\GainLegNatMax{} languages per area-priced model,
and $\ptax_\ell$ rises with $\TTP_\ell$ (Spearman $\rho = \RhoTTPMin$--$\RhoTTPMax$).
DeepSeek-OCR keeps the advantage for \GainLegDS{} of \GainNDS{} languages only because its coarse canvases charge most
languages what they charge English.
Per \tok{token} the gap is stark. At its legibility size, a Qwen2.5-VL token holds 22 English graphemes but a median of
6.1 in the other languages and 1.5 in Tamil.

\paragraph{The tax is robust and reaches comprehension.}
On held-out passages (Tab.~S4), thresholds correlate with the originals at $\rho \geq \RepRetestMin$ and the same languages are
unreadable.
Rendering changes and simulated scans move the median threshold by at most \RobustMaxPct\% (\Cref{tab:robust}, Sec.~S3).
Qwen2.5-VL-32B does not lower the tax, and its larger sizes for Arabic-script and Hebrew text raise the Gini coefficient
to \SclGiniRel{} (Tab.~S6).
At 32\px, larger than every legibility size, \QaPenNQA{} of \QaNQA{} and \QaPenNQB{} of \QaNQB{} languages lose ten
points or more of comprehension against the text, although the same pages are transcribed almost perfectly (Sec.~S4).
Glyph, trained on rendered text, understands \QaUndGl{} of the 30 languages from the image (English, Russian, Japanese
and Chinese in both scripts) and \QaTxtUndGl{} from the text (Sec.~S5).

\begin{table}[t]
  \centering\small
  \caption{\textbf{How the tax responds to the pages and the model.}
    Median threshold ratio and change in the Gini coefficient at equal legibility, against the standard setting, for
    \pmQA\,Qwen2.5-VL and \pmPO\,PaddleOCR-VL. The orange mark is the ratio of token widths.}
  \label{tab:robust}
\begin{tabular}{@{}l c c@{}}
\toprule
Change & Threshold ratio & Gini change \\
 & \ratioaxis & \\
\midrule
Uniform line height & \ratioscale{1.020}{1.073}{} & $+$0.01 / $-$0.06 \\
JPEG, quality 75 & \ratioscale{1.014}{1.005}{} & $-$0.01 / $+$0.01 \\
Serif fonts & \ratioscale{0.987}{1.006}{} & 0.00 / $-$0.02 \\
Rendered at each size & \ratioscale{1.016}{1.004}{} & $+$0.04 / $+$0.02 \\
Simulated scan, light & \ratioscale{1.022}{1.030}{} & $+$0.02 / 0.00 \\
Simulated scan, heavy & \ratioscale{1.133}{1.162}{} & $-$0.04 / $-$0.04 \\
\midrule
Language model $4\times$ larger & \ratioscale{1.090}{}{} & $+$0.17 \\
32-px tokens (Qwen3-VL) & \ratioscale{1.084}{}{1.143} & -- \\
\bottomrule
\end{tabular}

\end{table}

\paragraph{Discussion.}
A compression ratio is a ratio of areas, $\ar{\kappa_\ell}/\ar{\kappa_{\text{en}}}$, taken at one size.
It says how many \tok{tokens} a page takes but not whether the page is read, and \Cref{eq:vtp} shows what it leaves out,
the squared ratio of legibility sizes.
Because cost grows with the square of size, small differences in legibility become large differences in price.
A script that must be drawn 1.5 times larger than English pays 2.25 times as much for the same area.
\ul{Savings measured in English are therefore an upper bound for nearly every other script}, and the token capacities above
show by how much.
The persistence of the tokenizer's tax is the more consequential result.
Tokenizers overcharge languages because their vocabularies are fit to data dominated by a few
languages~\cite{petrov2023tokenizers, ahia2023allcost}.
That pixels overcharge the same languages suggests that the vision encoder inherits the same imbalance through what it
has been trained to read, which RQ2 tests directly.
Comprehension sharpens the point.
Understanding needs about 1.5 times the size that transcription needs where we can measure it, so \ul{prices based on
transcription are a lower bound on what reading costs}.

\finding{Pixels are not a fair encoding. At equal legibility, inequality grows \GiniRatioMin--\GiniRatioMax-fold and
follows the tokenizer's tax.}

\subsection{RQ2. Legibility is learned}
\label{sec:threshold}

\begin{figure*}[t]
  \centering
  \includegraphics[width=\textwidth]{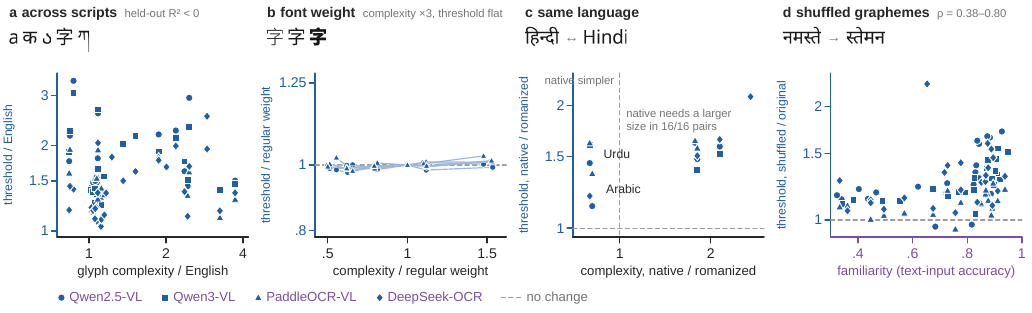}
  \caption{\textbf{Glyph complexity does not set the threshold.}
    (a)~It predicts nothing across scripts, and (b)~font weight leaves the threshold flat. (c)~A native script needs a
    larger size than its romanization, even where it is simpler. (d)~Shuffling the graphemes raises the threshold most
    for the languages the models know best.}
  \label{fig:complexity}
\end{figure*}

\paragraph{Not glyph complexity.}
Human readers need larger print for complex glyphs~\cite{zhang2007chinese, pelli2006feature}. These models do not
(\Cref{fig:complexity}, Sec.~S6).
No complexity measure predicts the threshold $\sz{\theta}$ of a held-out script better than the mean of the other scripts
(a).
From Light to Black, the perimetric complexity of Chinese, Japanese and Korean triples while $\sz{\theta}$ stays flat (b).
The native script needs a larger size than its romanization in all \PairN{} readable pairs, even for Urdu and Arabic,
whose text is simpler than Latin (c), and Japanese in kana alone needs a larger size than the usual mixed text.

\paragraph{Familiar text is partly guessed.}
Shuffling the graphemes within each word keeps every glyph and the page area but removes the language.
It raises the threshold for \CrutchRiseMin--\CrutchRiseMax\% of the languages, most for those the models know best
(d, $\rho = \CrutchRhoMin$--$\CrutchRhoMax$).
Below $\sz{s_{90}}$ a model often writes fluent text that is not on the page, as for Hindi in \Cref{fig:teaser}, and
for Qwen2.5-VL such guesses are \GuessReadQA\% of the failures on readable languages against \GuessUnreadQA\% on
unreadable ones.

\begin{figure*}[t]
  \centering
  \includegraphics[width=\textwidth]{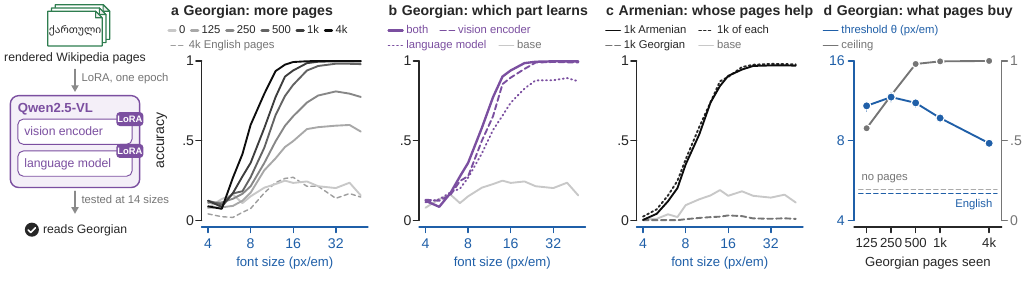}
  \caption{\textbf{Pages of a script make it legible.}
    (a)~Fine-tuned on rendered pages of Georgian, which it cannot read, Qwen2.5-VL learns to read it, (b)~nearly as well
    when only its vision encoder adapts. (c)~Armenian is learned only from Armenian pages. (d)~More pages lower the
    threshold, though not to that of English.}
  \label{fig:exposure}
\end{figure*}

\paragraph{Exposure is causal.}
Qwen2.5-VL never exceeds accuracy \GeoBaseMax{} on Georgian, but after 1,000 rendered pages it reads Georgian with
accuracy \GeoKaoneSixteen{} at 16\px, while four times as many English pages do nothing (\Cref{fig:exposure}a, Sec.~S7).
The vision encoder alone reaches \GeoVisSixteen, and the language model alone, with almost four times as many
parameters, reaches \GeoLlmSixteen{} (b).
What is learned is the script, since Armenian is learned from Armenian pages but not from Georgian ones (c).
Learning has two phases (d).
A few hundred pages raise the ceiling to \DoseFiveHundredCeil{} while the threshold stays near
\DoseFiveHundredTheta\px, and 4,000 pages lower it to \DoseKafourTheta\px, still \DoseKafourThetaEn{} times that of
English.
Architecture matters less.
The 14\% wider tokens of Qwen3-VL raise its sizes only \PsixRatio-fold, PaddleOCR-VL and InternVL3.5 differ from
Qwen2.5-VL by \SameTokRatio{} and \InternRatio{} at the same $\mdl{P}$ (Sec.~S9), and the 32B model reads no smaller.

\begin{figure}[t]
  \centering
  \includegraphics[width=\columnwidth]{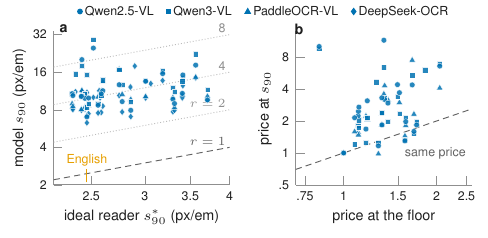}
  \caption{\textbf{The pixels are not the bottleneck.}
    (a)~Models need \IdealRMin--\IdealRMax{} times the size an ideal reader needs. (b)~At the floor no language costs over
    \IdealTaxMax{} times as much as English; models charge up to \VTPTopMax.}
  \label{fig:floor}
\end{figure}

\paragraph{Aleatoric and epistemic sources of the tax.}
\Cref{sec:decomp} splits a legibility size into an aleatoric floor $\sz{\sfloor{\ell}}$, set by what the pixels carry,
and an epistemic excess $\mdl{r_\ell}$, set by what the model has learned.
We measure it with an ideal reader for each language (\Cref{sec:setup}, Sec.~S8), which reads the audit's passages no better
than shuffled text: it knows the glyphs but not the language.
\ul{The pixels are not the bottleneck.}
The ideal reader reads every script at \IdealMin--\IdealMax\px, where the models need \ModelSninetyMin--\ModelSninetyMax\px
(\Cref{fig:floor}a), and at its floor no language would cost more than \IdealTaxMax{} times as much as English (b).
The floor rises with glyph complexity ($\rho = \IdealRhoC$), as print size does for human
readers~\cite{pelli2006feature}, while the models' thresholds do not ($\rho = \IdealModelsRhoC$).
\ul{The tax lies in the excess.}
Even in English the models need \IdealREnMin--\IdealREnMax{} times the floor, so the language prior does not carry them
below it, and the excess grows the less familiar the language ($\rho = \IdealRhoFamMin$ to $\IdealRhoFamMax$).
For the models whose cost grows with area, the excess alone explains \IdealShareMin--\IdealShareMax\% of the variation of
the tax across languages, and the floor at most \IdealShareScriptMax\%.
Georgian's floor, \IdealGeo\px, lies below that of English, so what Qwen2.5-VL still lacks after 4,000 pages
($\mdl{r} = \IdealGeoRKafour$ against \IdealREnQA{} in English) is excess that more pages could remove.
That the vision encoder does most of this learning places \ul{the epistemic gap in perception rather than in language}.
Below $\sz{s_{90}}$, a model that has not learned what the pixels carry writes fluent text that is not on the page;
\ul{these guesses are a calibration failure}, since the model answers confidently where its input is most uncertain.

\paragraph{What a visual token holds.}
At its legibility size, a token of Qwen2.5-VL holds \CapEnQA{} graphemes of English but a median of \CapMedQA{} in other
languages and \CapMinQA{} in \CapMinLang.
Read at the floor, the same token would hold \IdealCapEn{} graphemes of English and a median of \IdealCapMed{} elsewhere:
\ul{optical compression has an order of magnitude to gain}, most of it outside English.

\finding{Legibility is learned. An ideal reader reads every script at a few pixels per em; the models need several times
more, and the excess follows exposure rather than glyph complexity.}

\subsection{RQ3. Paying less}
\label{sec:using}

\begin{figure}[t]
  \centering
  \includegraphics[width=\columnwidth]{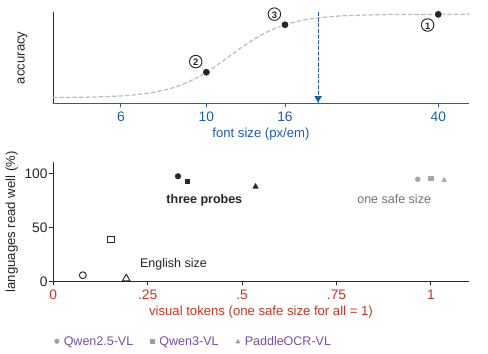}
  \caption{\textbf{Three probes size each language.}
    The top panel shows the rule.
    On fresh passages (bottom), three probes per language read nearly as many languages well as one safe size for
    all, with a third to half of its tokens.}
  \label{fig:sizing}
\end{figure}

\paragraph{Probe-based sizing.}
We fixed probe-based sizing (\Cref{sec:rules}) and its two baselines before evaluating them on held-out passages for
the three models priced by area (\Cref{fig:sizing}, Sec.~S10).
The English size reads only \LkHitEnMin--\LkHitEnMax\% of the languages well and one safe size reads
\LkHitSafeMin--\LkHitSafeMax\%.
Probe-based sizing reads \LkHitMin--\LkHitMax\% with a third to half of the \tok{tokens} of the safe size, and carries
over to most scripts it never saw, including Gujarati and Telugu.

\begin{figure}[t]
  \centering
  \includegraphics[width=\columnwidth]{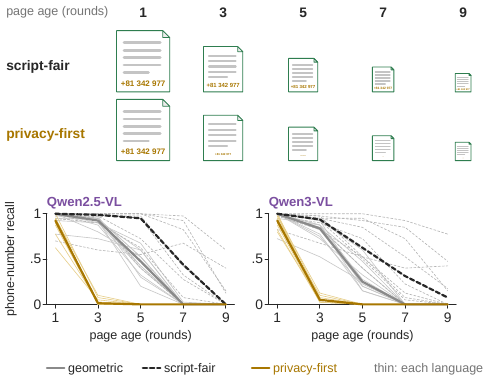}
  \caption{\textbf{Privacy-first forgetting.}
    The top panel shows one page as it is stored after 1 to 9 rounds.
    Privacy-first shrinking nearly erases the phone number by the third round in every language, while script-fair
    shrinking leaves it legible in some (bottom).}
  \label{fig:forgetting}
\end{figure}

\paragraph{Legibility-aware forgetting.}
Under the geometric schedule, scripts with large $\sz{s_{90}}$ fade first (\Cref{fig:forgetting}, Sec.~S11).
The script-fair schedule evens this out but keeps personal data legible where scripts need large sizes, and both models
still recall phone numbers on Thai pages after nine rounds.
The privacy-first schedule cuts phone-number recall to at most 0.12 by the third round in all ten languages, while
accuracy on the passage changes by at most \SelGistMaxQBFast.

\paragraph{Discussion.}
Both policies work because legibility curves differ between languages mainly in where they rise, not in how.
With slope and guess rate fixed per model, two probes locate the threshold, which is what RQ2 predicts if languages
differ mostly in exposure.
Probes fail only where no size works.
The safe size also misses Lao for Qwen3-VL, because \ul{no rendering policy can buy knowledge the model lacks}.
The steepness of the curves is what makes forgetting controllable.
Accuracy falls from near ceiling to near the guess rate within about a factor of two in size, so a modest extra shrink
of the contact line crosses its threshold while the passage stays above its own.
Forgetting is also a question of fairness.
\ul{A uniform schedule forgets non-Latin scripts first}, so their speakers lose context sooner, while a script-fair
schedule keeps their personal data longest.
Privacy-first shrinking resolves this by deciding what to forget separately from how fast each script fades.

\finding{The curves lower the cost. Three probes per language match one safe size with a third to half of its tokens,
and privacy-first shrinking erases phone numbers in every script.}

\section{Conclusion}
\label{sec:conclusion}

Rendering text as images does not make languages equal.
Priced at the size where a model can read them, pixels are more unequal than they look and inherit the tokenizer's tax.
The size a script needs is set by how much of it the model has seen, not by its glyphs: an ideal reader reads every
script at a few pixels per em, and much of this epistemic cost can be removed with rendered pages of the script.
Compression ratios should therefore be reported at equal legibility, and the cheapest way to lower the price of a script
is to show the model more of it.
Our study covers open models, rendered pages and one source of text, and its ideal reader bounds the floor only from
above, so the excess is if anything larger.
For vision-language models, legibility is learned, not seen.
\section*{LLM Usage Statement}
We used Claude (Anthropic) as an AI assistant throughout this work, including for ideation, code, experiments, figures,
related work and writing.
The authors directed and reviewed all of it and take full responsibility for the paper.

{
    \small
    \bibliographystyle{ieeenat_fullname}
    \bibliography{main}
}

\appendix


\renewcommand{\thesection}{S\arabic{section}}
\renewcommand{\thetable}{S\arabic{table}}
\renewcommand{\thefigure}{S\arabic{figure}}
\renewcommand{\theHsection}{S\arabic{section}}
\renewcommand{\theHtable}{S\arabic{table}}
\renewcommand{\theHfigure}{S\arabic{figure}}
\setcounter{section}{0}
\setcounter{table}{0}
\setcounter{figure}{0}

\renewcommand{\floatpagefraction}{0.8}
\renewcommand{\dblfloatpagefraction}{0.8}

This supplement follows the order of the main paper. \Cref{sec:s-pages} describes how the pages are made and
scored, and \Cref{sec:s-curves} how the curves are fitted, with every curve and its data. \Cref{sec:s-robust,sec:s-qa,sec:s-glyph}
check the audit against other pages, larger models and comprehension, \Cref{sec:s-complexity,sec:s-exposure,sec:s-ideal,sec:s-internvl}
give the tests of what sets the threshold, and \Cref{sec:s-sizing,sec:s-forgetting} the two uses.

\section{Pages, models and scoring}
\label{sec:s-pages}

\paragraph{Content.}
Every page holds one passage of Belebele~\cite{bandarkar2024belebele}, whose passages are translations of the same
FLORES-200 articles~\cite{nllb2022}, or, for the four romanized variants, Belebele's own transliterations of them, so
every language shows the same content. \Cref{tab:s-languages} lists the
variants. The audit uses the 30 core variants and 40 passages each, and the extended set serves only to evaluate
per-language sizing; the repetition of the audit and the sizing evaluation use passages of later ranks, which the
audit did not use.

\paragraph{Rendering.}
Each passage is laid out by Chromium with HarfBuzz shaping, in the Noto font of its script, 40\,em wide with a
1\,em margin and the font's own line height, and rendered once at 48 pixels per em. A page at size $s$ is this
master reduced by a box filter (area averaging) by the factor $s/48$; a uniform line height and rendering directly
at each size are tested in \Cref{tab:s-robust}. The layout area $\kappa$ is the area of the text block, without the
margins, at 1\,px/em.

\paragraph{Visual tokens.}
Pages are padded with white to whole tokens, so a model whose tokens cover $P\times P$ pixels sees exactly
$\lceil w/P\rceil\lceil h/P\rceil$ tokens; the count of image tokens in every prompt was checked against it. The cost
model $T(s)=\kappa s^2/P^2$ counts the tokens of the text block and leaves out the margin of 1\,em around it, which
carries no text. DeepSeek-OCR reads square canvases of 512, 640, 1024 and 1280 pixels with a fixed number of tokens
each; we place the page, without rescaling, on the smallest that holds it, so its cost is a step function of size,
the same for every language, and at 32\,px/em, the size after 24 in our grid, the page no longer fits. Its prices are
counted in these canvas tokens. InternVL3.5 cuts the page into tiles of 448 pixels.
\Cref{tab:s-models} lists the checkpoints.

\paragraph{Reading and scoring.}
Each model transcribes each page with greedy decoding, prompted with ``Transcribe all the text in the image exactly
as it appears. Output only the text.'' (DeepSeek-OCR and PaddleOCR-VL use their own OCR instructions). Reference and
transcription are normalized to NFC, stripped of whitespace and split into grapheme clusters; accuracy is one
minus the grapheme edit distance divided by the length of the reference, floored at zero, and zero when the
output runs into the length limit (repetition loops). Whitespace is ignored because Chromium breaks lines inside
words in scripts without spaces, and a model that reproduces the line breaks should not pay for them.

\begin{table*}[!t]\centering\scriptsize
\caption{Language variants, with the area $\kappa$ of the same content relative to English. $\dagger$: script never used while designing the method.}\label{tab:s-languages}
\begin{tabular}{@{}llll@{\hskip 1.5em}llll@{}}\toprule
\multicolumn{4}{c}{Core set} & \multicolumn{4}{c}{Extended set} \\
Variant & Script & Font & $\kappa/\kappa_{\text{en}}$ & Variant & Script & Font & $\kappa/\kappa_{\text{en}}$ \\
\midrule
English & Latn & Sans & 1.00 & French & Latn & Sans & 1.16 \\
Vietnamese & Latn & Sans & 1.05 & German & Latn & Sans & 1.20 \\
Swahili & Latn & Sans & 1.07 & Polish & Latn & Sans & 1.09 \\
Yoruba & Latn & Sans & 0.89 & Turkish & Latn & Sans & 1.02 \\
Hindi (Latin) & Latn & Sans & 1.16 & Hausa & Latn & Sans & 1.09 \\
Bengali (Latin) & Latn & Sans & 1.13 & Uzbek & Latn & Sans & 1.12 \\
Sinhala (Latin) & Latn & Sans & 1.32 & Nepali (Latin) & Latn & Sans & 1.13 \\
Urdu (Latin) & Latn & Sans & 1.23 & Arabic (Latin) & Latn & Sans & 1.15 \\
Russian & Cyrl & Sans & 1.25 & Kazakh & Cyrl & Sans & 1.14 \\
Serbian & Cyrl & Sans & 1.09 & Mongolian & Cyrl & Sans & 1.16 \\
Greek & Grek & Sans & 1.26 & Persian & Arab & Sans~Arabic & 1.33 \\
Arabic & Arab & Sans~Arabic & 1.22 & Nepali & Deva & Sans~Devanagari & 0.77 \\
Urdu & Arab & Sans~Arabic & 1.34 & Marathi & Deva & Sans~Devanagari & 0.80 \\
Hebrew & Hebr & Sans~Hebrew & 0.80 & Punjabi$^\dagger$ & Guru & Sans~Gurmukhi & 0.82 \\
Hindi & Deva & Sans~Devanagari & 0.79 & Gujarati$^\dagger$ & Gujr & Sans~Gujarati & 0.79 \\
Bengali & Beng & Sans~Bengali & 0.89 & Odia$^\dagger$ & Orya & Sans~Oriya & 0.94 \\
Tamil & Taml & Sans~Tamil & 1.40 & Telugu$^\dagger$ & Telu & Sans~Telugu & 0.95 \\
Malayalam & Mlym & Sans~Malayalam & 1.27 & Kannada$^\dagger$ & Knda & Sans~Kannada & 1.05 \\
Sinhala & Sinh & Sans~Sinhala & 1.20 & Lao$^\dagger$ & Laoo & Sans~Lao & 1.04 \\
Thai & Thai & Sans~Thai & 0.98 & Tigrinya & Ethi & Sans~Ethiopic & 0.83 \\
Khmer & Khmr & Sans~Khmer & 0.96 &  &  &  &  \\
Burmese & Mymr & Sans~Myanmar & 1.99 &  &  &  &  \\
Chinese (Simpl.) & Hans & Sans~CJK SC & 0.71 &  &  &  &  \\
Chinese (Trad.) & Hant & Sans~CJK TC & 0.70 &  &  &  &  \\
Japanese & Jpan & Sans~CJK JP & 0.96 &  &  &  &  \\
Korean & Hang & Sans~CJK KR & 0.83 &  &  &  &  \\
Georgian & Geor & Sans~Georgian & 1.38 &  &  &  &  \\
Armenian & Armn & Sans~Armenian & 1.34 &  &  &  &  \\
Amharic & Ethi & Sans~Ethiopic & 0.82 &  &  &  &  \\
Tibetan & Tibt & Serif Tibetan & 1.84 &  &  &  &  \\
\bottomrule\end{tabular}
\end{table*}

\begin{table*}[!t]\centering\scriptsize
\caption{Models, with the exact checkpoints used. $P$: pixels per side covered by one visual token.}\label{tab:s-models}
\begin{tabular}{@{}lllcl@{}}\toprule
Model & Checkpoint & Revision & $P$ & Image input \\
\midrule
Qwen2.5-VL & \texttt{Qwen/Qwen2.5-VL-7B-Instruct} & \texttt{cc59489813} & 28 & native resolution \\
Qwen3-VL & \texttt{Qwen/Qwen3-VL-8B-Instruct} & \texttt{0c351dd01e} & 32 & native resolution \\
PaddleOCR-VL & \texttt{PaddlePaddle/PaddleOCR-VL} & \texttt{7fa00a8c55} & 28 & native resolution \\
DeepSeek-OCR & \texttt{deepseek-ai/DeepSeek-OCR} & \texttt{9f30c71f44} & 64 & fixed canvases \\
Qwen2.5-VL-32B & \texttt{Qwen/Qwen2.5-VL-32B-Instruct} & \texttt{7cfb30d71a} & 28 & native resolution \\
Glyph & \texttt{zai-org/Glyph} & \texttt{074a0727f3} & 28 & native resolution \\
InternVL3.5 & \texttt{OpenGVLab/InternVL3\_5-8B-HF} & \texttt{741a7d0302} & 28 & 448-px tiles \\
\bottomrule\end{tabular}
\end{table*}

\section{Legibility curves}
\label{sec:s-curves}

\paragraph{Fitting.}
For each model and variant, the psychometric function of the main paper is fitted by maximum likelihood, with the
graphemes of all passages at a size as binomial trials (number correct: reference length minus edit distance).
Parameters are bounded ($1\le\theta\le64$\,px/em, $0.05\le\sigma\le2$, $\lambda\le0.6$, $\gamma\le0.3$) and the
fit is started from five thresholds spread over the tested sizes. Intervals come from 1,000 resamples of the
passages, with the same resampled passages for every language and model, so that ratios and Gini coefficients
have joint intervals. Passages differ in difficulty, and this variation enters through the resampling. A
beta-binomial likelihood with one overdispersion parameter for all sizes, which we tried first, moved the fitted
curves away from the data where the passages at a size split into complete failures and near-perfect reads: the
failures pulled the fitted mean down and the threshold up. \Cref{fig:s-curves-qwen25vl_7b,fig:s-curves-qwen3vl_8b,fig:s-curves-paddleocr_vl,fig:s-curves-deepseek_ocr}
show every curve with its data. As a check, the fitted legibility size agrees with a model-free one, the size at which
the interpolated mean accuracy has risen 90\% of the way to the observed ceiling: over the 95 readable curves, their
ratio has a median of 0.98 and lies between 0.73 and 1.10.

\paragraph{Legibility size and readability.}
The legibility size $s_{90}=\theta\exp(\sigma\Phi^{-1}(0.9))$ is the size at which the curve has covered 90\% of
the way from the guess rate to the ceiling. A variant is readable for a model if its measured accuracy at the
largest tested size is at least 0.5 and $s_{90}$ lies within the tested sizes; otherwise the fitted curve would be
an extrapolation, and the variant enters no price. Per-variant values are in \Cref{tab:s-audit}.

\paragraph{Repetition.}
Repeated on 40 passages that the audit did not use, the measurement gives the results of \Cref{tab:s-replication}.
Inequality grows again, by \RepDGMin--\RepDGMax{} Gini points, the same variants are unreadable, and the thresholds of
Qwen3-VL are \RepPsix{} times those of Qwen2.5-VL.

\newcommand{\scurves}[2]{%
\begin{figure*}[p]
  \centering
  \includegraphics[width=\textwidth]{figs/supp_curves_#1.pdf}
  \caption{\textbf{Legibility curves of #2.} Points: mean accuracy over 40 passages; line: the fitted curve; dashed:
    $s_{90}$. Grey: not readable at any size.}
  \label{fig:s-curves-#1}
\end{figure*}}
\scurves{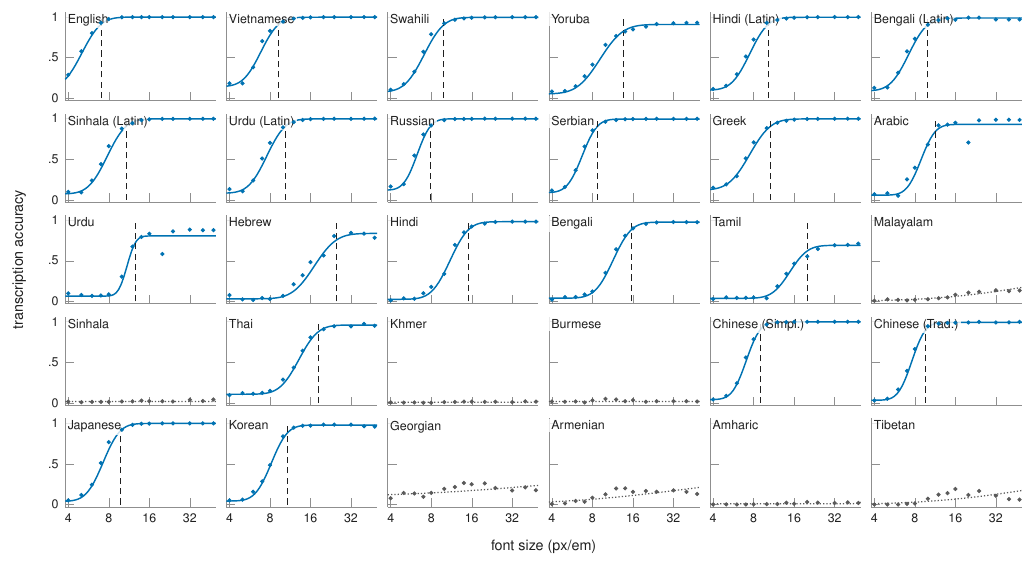}{Qwen2.5-VL}
\scurves{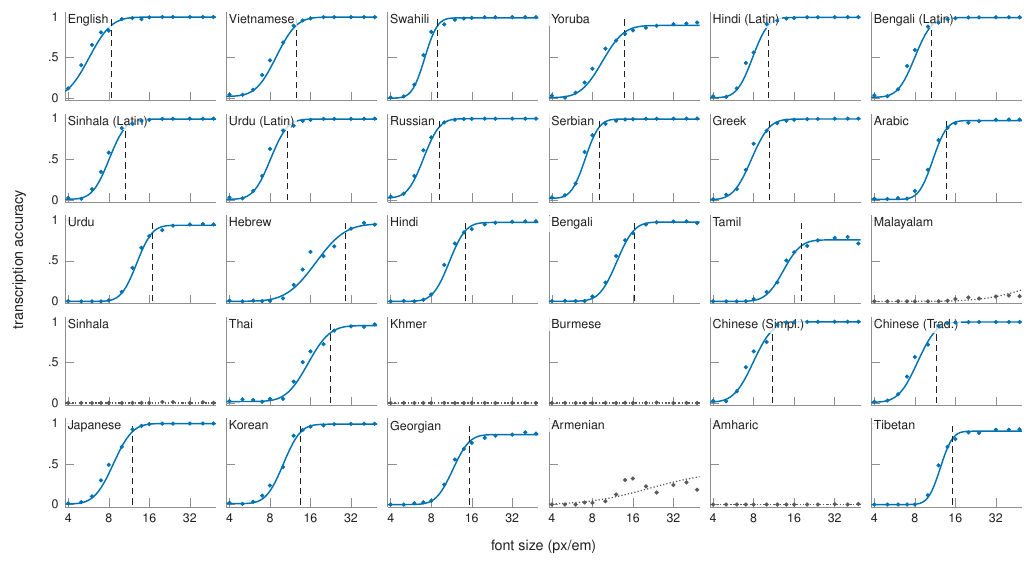}{Qwen3-VL}
\scurves{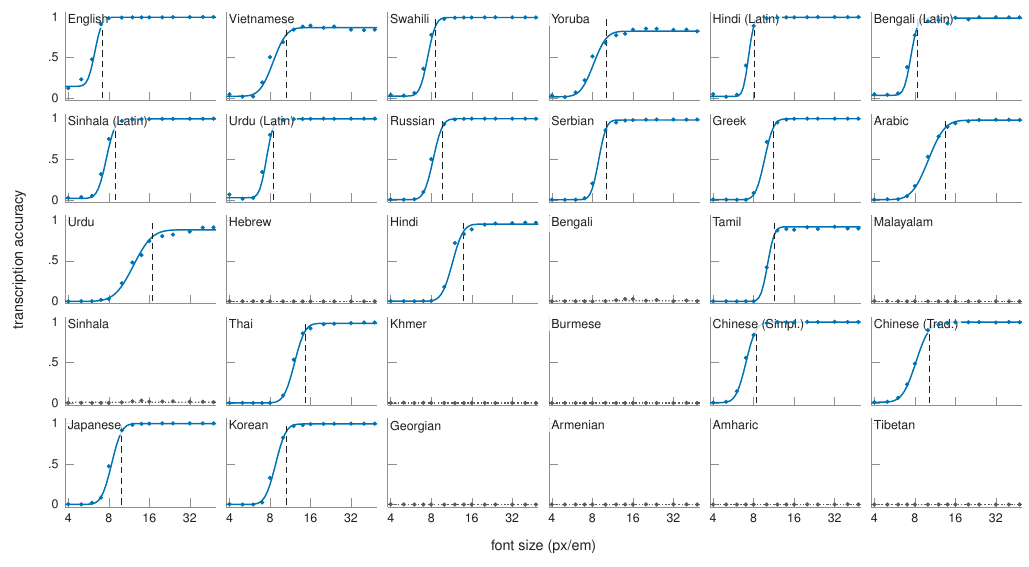}{PaddleOCR-VL}
\scurves{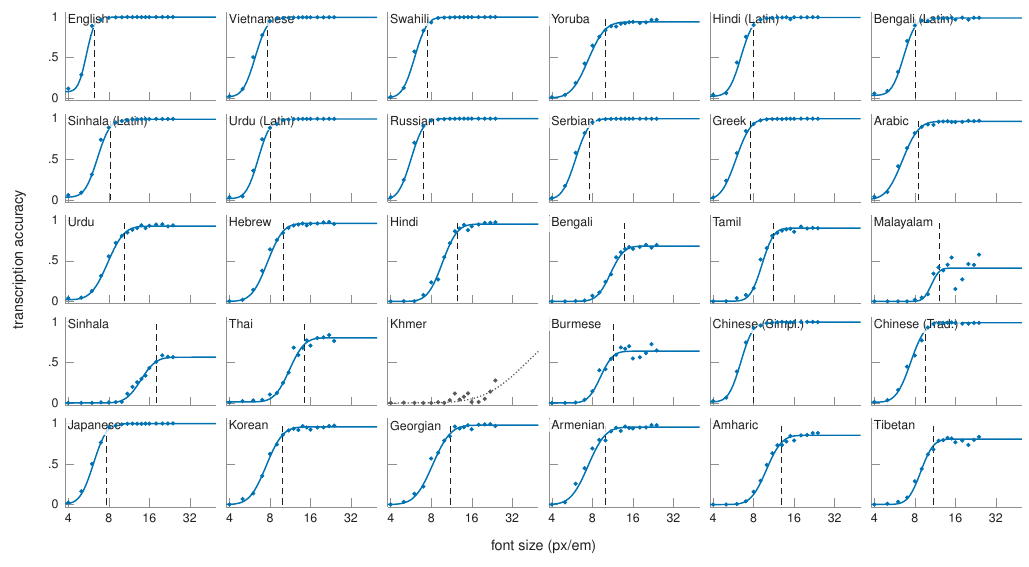}{DeepSeek-OCR}
\begin{table*}[!t]\centering\scriptsize
\caption{The audit, per variant. Sizes in px/em. In italics: the accuracy at the largest size of a variant that the model cannot read.}\label{tab:s-audit}
\resizebox{\textwidth}{!}{%
\begin{tabular}{@{}lcccccccccccccc@{}}\toprule
 & & & \multicolumn{3}{c}{Qwen2.5-VL} & \multicolumn{3}{c}{Qwen3-VL} & \multicolumn{3}{c}{PaddleOCR-VL} & \multicolumn{3}{c}{DeepSeek-OCR} \\
Variant & $\kappa/\kappa_{\text{en}}$ & $C/C_{\text{en}}$ & $\theta$ [95\% CI] & $s_{90}$ & $\VTP$ & $\theta$ [95\% CI] & $s_{90}$ & $\VTP$ & $\theta$ [95\% CI] & $s_{90}$ & $\VTP$ & $\theta$ [95\% CI] & $s_{90}$ & $\VTP$ \\
\midrule
English & 1.00 & 1.00 & 5.0 [4.7, 5.3] & 7.0 & 1.00 & 5.7 [5.5, 6.0] & 8.4 & 1.00 & 6.3 [6.1, 6.4] & 7.1 & 1.00 & 5.5 [5.4, 5.5] & 6.3 & 1.00 \\
Vietnamese & 1.05 & 1.15 & 6.8 [6.7, 7.0] & 9.3 & 1.84 & 8.9 [8.5, 9.3] & 12.6 & 2.38 & 8.4 [8.0, 8.9] & 10.6 & 2.33 & 6.2 [6.1, 6.4] & 7.7 & 1.00 \\
Swahili & 1.07 & 1.05 & 7.1 [6.8, 7.3] & 9.9 & 2.15 & 7.2 [7.0, 7.4] & 8.9 & 1.21 & 7.5 [7.3, 7.8] & 8.7 & 1.59 & 6.0 [5.9, 6.2] & 7.4 & 1.00 \\
Yoruba & 0.89 & 1.08 & 9.1 [8.7, 9.4] & 13.5 & 3.31 & 9.5 [9.1, 9.9] & 13.8 & 2.40 & 8.2 [7.8, 8.4] & 10.2 & 1.84 & 7.4 [7.2, 7.6] & 10.0 & 1.00 \\
Hindi (Latin) & 1.16 & 1.04 & 7.5 [7.1, 7.9] & 10.2 & 2.47 & 7.9 [7.5, 8.2] & 10.3 & 1.74 & 7.3 [7.2, 7.5] & 8.0 & 1.48 & 6.4 [6.3, 6.6] & 7.9 & 1.00 \\
Bengali (Latin) & 1.13 & 1.02 & 7.2 [7.0, 7.4] & 9.9 & 2.24 & 8.0 [7.7, 8.3] & 10.7 & 1.82 & 7.5 [7.3, 7.7] & 8.4 & 1.57 & 6.6 [6.4, 6.8] & 8.1 & 1.00 \\
Sinhala (Latin) & 1.32 & 1.07 & 7.8 [7.5, 8.1] & 10.8 & 3.10 & 8.1 [7.8, 8.3] & 10.7 & 2.15 & 7.7 [7.4, 7.9] & 8.9 & 2.07 & 6.6 [6.5, 6.7] & 8.2 & 1.00 \\
Urdu (Latin) & 1.23 & 1.06 & 7.6 [7.3, 7.8] & 10.4 & 2.71 & 8.1 [7.8, 8.3] & 10.8 & 2.04 & 7.5 [7.3, 7.8] & 8.5 & 1.76 & 6.5 [6.4, 6.7] & 8.1 & 1.00 \\
Russian & 1.25 & 1.11 & 6.3 [6.1, 6.4] & 7.9 & 1.60 & 7.0 [6.7, 7.3] & 9.2 & 1.52 & 8.3 [8.0, 8.6] & 9.7 & 2.32 & 5.7 [5.6, 5.8] & 7.0 & 1.00 \\
Serbian & 1.09 & 1.12 & 6.7 [6.5, 6.9] & 8.7 & 1.68 & 7.1 [6.9, 7.3] & 9.0 & 1.26 & 8.9 [8.7, 9.1] & 10.1 & 2.22 & 6.0 [5.9, 6.1] & 7.5 & 1.00 \\
Greek & 1.26 & 1.07 & 7.5 [7.2, 7.7] & 10.7 & 2.95 & 7.7 [7.5, 7.9] & 10.5 & 1.98 & 9.6 [9.4, 9.9] & 11.3 & 3.16 & 5.9 [5.8, 6.1] & 7.6 & 1.00 \\
Arabic & 1.22 & 0.84 & 8.9 [8.5, 9.3] & 11.4 & 3.20 & 10.9 [10.5, 11.3] & 13.8 & 3.30 & 10.1 [9.9, 10.3] & 13.4 & 4.30 & 6.5 [6.3, 6.7] & 8.6 & 1.00 \\
Urdu & 1.34 & 0.84 & 10.9 [10.6, 11.3] & 12.7 & 4.38 & 12.9 [12.4, 13.4] & 16.8 & 5.39 & 12.2 [11.9, 12.6] & 16.8 & 7.49 & 7.8 [7.6, 8.1] & 10.4 & 1.00 \\
Hebrew & 0.80 & 0.87 & 17.1 [15.7, 18.4] & 25.0 & 10.08 & 17.5 [16.5, 18.6] & 29.1 & 9.62 & \multicolumn{3}{c}{\textit{0.00}} & 7.7 [7.5, 7.9] & 10.0 & 1.00 \\
Hindi & 0.79 & 1.87 & 11.0 [10.7, 11.4] & 15.2 & 3.70 & 10.9 [10.6, 11.2] & 14.4 & 2.34 & 11.5 [11.3, 11.6] & 13.8 & 2.98 & 9.7 [9.4, 10.0] & 12.5 & 1.52 \\
Bengali & 0.89 & 2.18 & 11.4 [11.1, 11.7] & 15.6 & 4.41 & 12.1 [11.8, 12.5] & 16.4 & 3.39 & \multicolumn{3}{c}{\textit{0.00}} & 10.9 [10.6, 11.2] & 13.7 & 1.52 \\
Tamil & 1.40 & 2.46 & 14.9 [14.5, 15.3] & 20.2 & 11.55 & 13.3 [13.0, 13.7] & 18.0 & 6.43 & 10.2 [9.9, 10.4] & 11.4 & 3.59 & 9.2 [8.9, 9.5] & 11.3 & 1.00 \\
Malayalam & 1.27 & 2.89 & \multicolumn{3}{c}{\textit{0.13}} & \multicolumn{3}{c}{\textit{0.06}} & \multicolumn{3}{c}{\textit{0.00}} & 10.6 [10.3, 11.2] & 12.2 & 1.00 \\
Sinhala & 1.20 & 2.89 & \multicolumn{3}{c}{\textit{0.04}} & \multicolumn{3}{c}{\textit{0.00}} & \multicolumn{3}{c}{\textit{0.01}} & 13.8 [12.9, 15.1] & 17.9 & 3.74 \\
Thai & 0.98 & 1.08 & 13.1 [12.6, 13.6] & 18.2 & 6.59 & 15.3 [14.5, 16.2] & 22.3 & 6.91 & 12.2 [11.9, 12.4] & 14.6 & 4.09 & 11.2 [10.8, 11.6] & 14.5 & 1.52 \\
Khmer & 0.96 & 1.86 & \multicolumn{3}{c}{\textit{0.02}} & \multicolumn{3}{c}{\textit{0.00}} & \multicolumn{3}{c}{\textit{0.00}} & \multicolumn{3}{c}{\textit{0.28}} \\
Burmese & 1.99 & 2.01 & \multicolumn{3}{c}{\textit{0.02}} & \multicolumn{3}{c}{\textit{0.00}} & \multicolumn{3}{c}{\textit{0.00}} & 9.2 [8.7, 9.7] & 11.4 & 1.00 \\
Chinese (Simpl.) & 0.71 & 3.25 & 7.0 [6.9, 7.2] & 9.0 & 1.17 & 8.0 [7.7, 8.2] & 11.1 & 1.25 & 7.0 [6.9, 7.1] & 8.3 & 0.98 & 6.4 [6.3, 6.5] & 7.9 & 1.00 \\
Chinese (Trad.) & 0.70 & 3.72 & 7.6 [7.4, 7.8] & 9.6 & 1.30 & 8.4 [8.1, 8.7] & 11.6 & 1.33 & 8.1 [8.0, 8.3] & 10.3 & 1.44 & 7.4 [7.3, 7.6] & 9.5 & 1.00 \\
Japanese & 0.96 & 2.43 & 7.3 [7.0, 7.5] & 9.7 & 1.84 & 8.7 [8.3, 9.0] & 12.0 & 1.97 & 8.4 [8.2, 8.6] & 10.0 & 1.89 & 6.1 [6.0, 6.3] & 7.7 & 1.00 \\
Korean & 0.83 & 2.36 & 8.2 [8.0, 8.4] & 10.8 & 1.97 & 10.1 [9.8, 10.3] & 13.5 & 2.15 & 8.8 [8.5, 9.1] & 10.5 & 1.81 & 7.5 [7.3, 7.7] & 10.0 & 1.00 \\
Georgian & 1.38 & 1.36 & \multicolumn{3}{c}{\textit{0.18}} & 11.6 [11.1, 12.1] & 15.4 & 4.66 & \multicolumn{3}{c}{\textit{0.00}} & 8.2 [7.9, 8.5] & 11.2 & 1.00 \\
Armenian & 1.34 & 1.17 & \multicolumn{3}{c}{\textit{0.13}} & \multicolumn{3}{c}{\textit{0.18}} & \multicolumn{3}{c}{\textit{0.00}} & 7.4 [7.2, 7.7] & 10.0 & 1.00 \\
Amharic & 0.82 & 1.23 & \multicolumn{3}{c}{\textit{0.02}} & \multicolumn{3}{c}{\textit{0.01}} & \multicolumn{3}{c}{\textit{0.00}} & 9.9 [9.7, 10.3] & 13.0 & 1.52 \\
Tibetan & 1.84 & 1.52 & \multicolumn{3}{c}{\textit{0.06}} & 12.4 [11.9, 12.9] & 15.2 & 6.05 & \multicolumn{3}{c}{\textit{0.00}} & 8.8 [8.5, 9.2] & 11.0 & 1.00 \\
\bottomrule\end{tabular}
}
\end{table*}

\begin{table*}[!t]\centering\scriptsize
\caption{The audit repeated on 40 passages never used before. $\rho$: Spearman correlation; $R^2$: complexity regression on held-out scripts.}\label{tab:s-replication}
\begin{tabular}{@{}lccccccc@{}}\toprule
 & Gini & Gini increase & readability & \multicolumn{2}{c}{thresholds vs.\ original} & & \\
Model & size $\to$ legibility & [95\% CI] & changed & $\rho$ & ratio & $\rho(\VTP,\TTP)$ & $R^2$ \\
\midrule
Qwen2.5-VL & 0.11 $\to$ 0.36 & 0.24 [0.22, 0.27] & 0 & 0.98 & 1.01 & 0.75 & -0.63 \\
Qwen3-VL & 0.13 $\to$ 0.36 & 0.23 [0.21, 0.25] & 0 & 0.99 & 1.02 & 0.53 & -0.63 \\
PaddleOCR-VL & 0.11 $\to$ 0.30 & 0.20 [0.17, 0.22] & 0 & 0.99 & 1.01 & 0.73 & -1.00 \\
DeepSeek-OCR & 0.00 $\to$ 0.13 & 0.15 [0.12, 0.21] & 0 & 0.99 & 1.01 & 0.30 & -0.11 \\
\bottomrule\end{tabular}
\end{table*}

\section{Rendering, scans and scale}
\label{sec:s-robust}

The rendering changes and simulated scans of the main paper's Table~2 use 20 passages per variant, and
\Cref{tab:s-robust} gives them in full. The scans blur, rotate, add noise to and compress each page, at two strengths.
Writing the instruction in the language of the page instead of English, for Arabic, Hindi, Korean, Russian, Thai and
Chinese, changes the threshold of that language by a factor of \PromptMin{} to \PromptMax.
\Cref{tab:s-scale} compares the 7B and 32B models of Qwen2.5-VL, which share the encoder architecture, token size and
tokenizer but are trained separately: the larger model reads no smaller, and Arabic-script and Hebrew text cost it
more.

\begin{table*}[!t]\centering\scriptsize
\caption{Rendering changes and simulated scans, each against the standard setting.}\label{tab:s-robust}
\begin{tabular}{@{}llccccc@{}}\toprule
 & & & median & Gini & Gini, & $\rho$ of prices \\
Model & Change & $n$ & $\theta$ ratio & size $\to$ legibility & standard & with standard \\
\midrule
Qwen2.5-VL & Uniform line height & 21 & 1.02 & 0.12 $\to$ 0.37 & 0.37 & 0.98 \\
 & JPEG, quality 75 & 22 & 1.01 & 0.11 $\to$ 0.34 & 0.36 & 0.99 \\
 & Serif fonts & 22 & 0.99 & 0.12 $\to$ 0.35 & 0.36 & 0.98 \\
 & Rendered at each size & 22 & 1.02 & 0.11 $\to$ 0.40 & 0.36 & 0.99 \\
 & Simulated scan, light & 22 & 1.02 & 0.11 $\to$ 0.38 & 0.36 & 0.99 \\
 & Simulated scan, heavy & 22 & 1.13 & 0.11 $\to$ 0.32 & 0.36 & 0.97 \\
PaddleOCR-VL & Uniform line height & 20 & 1.07 & 0.12 $\to$ 0.21 & 0.27 & 0.96 \\
 & JPEG, quality 75 & 20 & 1.00 & 0.11 $\to$ 0.27 & 0.27 & 0.99 \\
 & Serif fonts & 20 & 1.01 & 0.12 $\to$ 0.25 & 0.27 & 0.96 \\
 & Rendered at each size & 20 & 1.00 & 0.10 $\to$ 0.29 & 0.27 & 0.98 \\
 & Simulated scan, light & 20 & 1.03 & 0.11 $\to$ 0.27 & 0.27 & 0.97 \\
 & Simulated scan, heavy & 20 & 1.16 & 0.11 $\to$ 0.23 & 0.27 & 0.96 \\
\bottomrule\end{tabular}
\end{table*}

\begin{table}[!htb]\centering\scriptsize
\caption{A larger language model and a second token architecture. Thresholds (px/em) and prices of Qwen2.5-VL at 7B and 32B and of InternVL3.5, which is priced by its tiles. In italics: the accuracy at the largest size of a variant that the model cannot read.}\label{tab:s-scale}
\begin{tabular}{@{}lcccccc@{}}\toprule
 & \multicolumn{2}{c}{Qwen2.5-VL 7B} & \multicolumn{2}{c}{32B} & \multicolumn{2}{c}{InternVL3.5} \\
Variant & $\theta$ & $\VTP$ & $\theta$ & $\VTP$ & $\theta$ & $\VTP$ \\
\midrule
English & 5.0 & 1.00 & 5.6 & 1.00 & 5.6 & 1.00 \\
Vietnamese & 6.8 & 1.84 & 7.5 & 1.90 & 9.4 & 3.00 \\
Swahili & 7.1 & 2.15 & 7.9 & 2.14 & 8.8 & 3.00 \\
Yoruba & 9.1 & 3.31 & 9.7 & 3.58 & 9.6 & 3.00 \\
Hindi (Latin) & 7.5 & 2.47 & 7.9 & 2.14 & 7.7 & 3.00 \\
Bengali (Latin) & 7.2 & 2.24 & 8.2 & 2.40 & 8.6 & 3.00 \\
Sinhala (Latin) & 7.8 & 3.10 & 8.6 & 3.18 & 8.5 & 3.00 \\
Urdu (Latin) & 7.6 & 2.71 & 8.3 & 2.64 & 7.7 & 3.00 \\
Russian & 6.3 & 1.60 & 6.6 & 1.79 & 10.3 & 3.00 \\
Serbian & 6.7 & 1.68 & 7.2 & 1.77 & 11.7 & 3.00 \\
Greek & 7.5 & 2.95 & 8.2 & 2.88 & 16.2 & 4.00 \\
Arabic & 8.9 & 3.20 & 13.9 & 13.18 & \multicolumn{2}{c}{\textit{0.03}} \\
Urdu & 10.9 & 4.38 & 25.9 & 20.61 & \multicolumn{2}{c}{\textit{0.03}} \\
Hebrew & 17.1 & 10.08 & 24.5 & 24.62 & \multicolumn{2}{c}{\textit{0.02}} \\
Hindi & 11.0 & 3.70 & 11.4 & 3.63 & \multicolumn{2}{c}{\textit{0.05}} \\
Bengali & 11.4 & 4.41 & 12.3 & 4.46 & \multicolumn{2}{c}{\textit{0.04}} \\
Tamil & 14.9 & 11.55 & \multicolumn{2}{c}{\textit{0.46}} & \multicolumn{2}{c}{\textit{0.01}} \\
Malayalam & \multicolumn{2}{c}{\textit{0.13}} & \multicolumn{2}{c}{\textit{0.05}} & \multicolumn{2}{c}{\textit{0.01}} \\
Sinhala & \multicolumn{2}{c}{\textit{0.04}} & \multicolumn{2}{c}{\textit{0.04}} & \multicolumn{2}{c}{\textit{0.01}} \\
Thai & 13.1 & 6.59 & 16.8 & 11.59 & \multicolumn{2}{c}{\textit{0.06}} \\
Khmer & \multicolumn{2}{c}{\textit{0.02}} & \multicolumn{2}{c}{\textit{0.01}} & \multicolumn{2}{c}{\textit{0.02}} \\
Burmese & \multicolumn{2}{c}{\textit{0.02}} & \multicolumn{2}{c}{\textit{0.00}} & \multicolumn{2}{c}{\textit{0.00}} \\
Chinese (Simpl.) & 7.0 & 1.17 & 7.4 & 1.18 & 8.1 & 1.00 \\
Chinese (Trad.) & 7.6 & 1.30 & 7.8 & 1.23 & 9.2 & 3.00 \\
Japanese & 7.3 & 1.84 & 7.6 & 1.77 & 9.0 & 3.00 \\
Korean & 8.2 & 1.97 & 8.6 & 1.95 & 10.0 & 3.00 \\
Georgian & \multicolumn{2}{c}{\textit{0.18}} & \multicolumn{2}{c}{\textit{0.01}} & \multicolumn{2}{c}{\textit{0.01}} \\
Armenian & \multicolumn{2}{c}{\textit{0.13}} & \multicolumn{2}{c}{\textit{0.01}} & \multicolumn{2}{c}{\textit{0.00}} \\
Amharic & \multicolumn{2}{c}{\textit{0.02}} & \multicolumn{2}{c}{\textit{0.00}} & \multicolumn{2}{c}{\textit{0.00}} \\
Tibetan & \multicolumn{2}{c}{\textit{0.06}} & \multicolumn{2}{c}{\textit{0.02}} & \multicolumn{2}{c}{\textit{0.00}} \\
\bottomrule\end{tabular}
\end{table}

\section{Reading comprehension}
\label{sec:s-qa}

Each Belebele question has four answers; the model reads the passage, as an image at 6, 8, 10, 14, 20 and
32\,px/em or as text, and answers with one letter, scored by the most probable of the four letters. The question
alone, without the passage, sets the guess rate of the comprehension curve, which is otherwise fitted as the
transcription curves are, from 300 questions per variant. \Cref{tab:s-qa} lists the results.

\begin{table*}[!t]\centering\scriptsize
\caption{Reading comprehension. Accuracy from the text, the points lost by reading the image at 32\,px/em instead, and the comprehension legibility size (px/em), $>$32 if the image is not yet understood at 32\,px/em; ``--'': not understood even from the text.}\label{tab:s-qa}
\begin{tabular}{@{}lccccccccc@{}}\toprule
 & \multicolumn{3}{c}{Qwen2.5-VL} & \multicolumn{3}{c}{Qwen3-VL} & \multicolumn{3}{c}{Glyph} \\
Variant & text & loss at 32 & $s_{90}$ & text & loss at 32 & $s_{90}$ & text & loss at 32 & $s_{90}$ \\
\midrule
English & 0.93 & -1 & 9.0 & 0.95 & 0 & 10.5 & 0.87 & 0 & 11.4 \\
Vietnamese & 0.87 & 4 & 17.4 & 0.90 & 4 & 18.5 & 0.84 & 29 & $>$32 \\
Swahili & 0.47 & 3 & $>$32 & 0.67 & 11 & 21.7 & 0.66 & 21 & $>$32 \\
Yoruba & 0.32 & 3 & -- & 0.34 & 0 & -- & 0.35 & 4 & -- \\
Hindi (Latin) & 0.62 & 5 & 22.0 & 0.73 & 7 & 26.6 & 0.56 & 14 & $>$32 \\
Bengali (Latin) & 0.40 & 2 & -- & 0.49 & 9 & -- & 0.37 & 2 & -- \\
Sinhala (Latin) & 0.34 & 2 & -- & 0.38 & 0 & -- & 0.34 & 4 & -- \\
Urdu (Latin) & 0.44 & 3 & -- & 0.55 & 5 & $>$32 & 0.43 & 3 & -- \\
Russian & 0.88 & 0 & 12.6 & 0.91 & -1 & 14.7 & 0.84 & 8 & 22.2 \\
Serbian & 0.83 & 4 & 14.2 & 0.90 & 2 & 16.9 & 0.84 & 22 & $>$32 \\
Greek & 0.84 & 12 & $>$32 & 0.91 & 13 & 18.6 & 0.87 & 37 & $>$32 \\
Arabic & 0.84 & 13 & $>$32 & 0.91 & 27 & $>$32 & 0.84 & 44 & $>$32 \\
Urdu & 0.68 & 25 & $>$32 & 0.83 & 32 & $>$32 & 0.79 & 40 & $>$32 \\
Hebrew & 0.82 & 31 & $>$32 & 0.86 & 35 & $>$32 & 0.86 & 47 & $>$32 \\
Hindi & 0.73 & 6 & 23.9 & 0.83 & 19 & $>$32 & 0.75 & 34 & $>$32 \\
Bengali & 0.72 & 18 & $>$32 & 0.82 & 27 & $>$32 & 0.76 & 34 & $>$32 \\
Tamil & 0.66 & 33 & $>$32 & 0.79 & 37 & $>$32 & 0.75 & 34 & $>$32 \\
Malayalam & 0.67 & 29 & $>$32 & 0.82 & 43 & $>$32 & 0.78 & 36 & $>$32 \\
Sinhala & 0.57 & 26 & $>$32 & 0.74 & 41 & $>$32 & 0.69 & 35 & $>$32 \\
Thai & 0.82 & 24 & $>$32 & 0.88 & 33 & $>$32 & 0.82 & 42 & $>$32 \\
Khmer & 0.48 & 18 & -- & 0.75 & 34 & $>$32 & 0.66 & 32 & $>$32 \\
Burmese & 0.45 & 18 & -- & 0.71 & 34 & $>$32 & 0.25 & -9 & -- \\
Chinese (Simpl.) & 0.90 & 1 & 10.8 & 0.92 & -1 & 15.6 & 0.86 & 5 & 14.9 \\
Chinese (Trad.) & 0.89 & 0 & 11.5 & 0.90 & -1 & 14.0 & 0.87 & 8 & 25.1 \\
Japanese & 0.83 & 3 & 11.9 & 0.87 & 2 & 18.6 & 0.80 & 15 & 21.4 \\
Korean & 0.84 & 4 & 19.6 & 0.89 & 10 & 29.3 & 0.82 & 28 & $>$32 \\
Georgian & 0.66 & 29 & $>$32 & 0.77 & 35 & $>$32 & 0.76 & 38 & $>$32 \\
Armenian & 0.73 & 36 & $>$32 & 0.82 & 40 & $>$32 & 0.78 & 38 & $>$32 \\
Amharic & 0.37 & 6 & -- & 0.53 & 20 & $>$32 & 0.47 & 22 & $>$32 \\
Tibetan & 0.29 & 2 & -- & 0.33 & 4 & -- & 0.20 & -9 & -- \\
\bottomrule\end{tabular}
\end{table*}

\section{A model trained to read compressed text}
\label{sec:s-glyph}

Glyph~\cite{cheng2025glyph} is trained to read long contexts rendered as images. Asked to transcribe a page in most
non-Latin scripts, it writes fluent text in the script that is not on the page, or starts to reason about the task
instead, and its transcription accuracy stays near zero even at 24\,px/em and above. We therefore price it by
comprehension rather than transcription, with the protocol of \Cref{sec:s-qa}. A variant counts as understood from the image when the model understands its text (accuracy at least
0.2 above the guess rate), the image curve climbs at least half way from the guess rate to the text accuracy by
32\,px/em, and the comprehension legibility size lies within the tested sizes. For reference, the two general models are
priced the same way, and \Cref{tab:s-glyph} compares the three.

Glyph understands \QaTxtUndGl{} of the 30 variants from the text but only \QaUndGl{} from the image: English, Chinese in
both scripts, Japanese and Russian. For most of the others, accuracy from the image stays near the level that the question
alone gives, even at 32\,px/em. Among the five, prices at equal comprehension spread out as they do for the general
models: the Gini coefficient rises from \QaGiniEqGl{} to \QaGiniRelGl, and none of the \QaCheapEqGl{} variants that cost
less than English at equal size still does. The general models understand \QaUndQA{} and \QaUndQB{} variants from the
image, and their Gini rises from \QaGiniEqQA{} and \QaGiniEqQB{} to \QaGiniRelQA{} and \QaGiniRelQB. Training on
rendered text has not removed the tax, nor made most scripts readable.

\begin{table}[!htb]\centering\scriptsize
\caption{The audit priced by comprehension, over variants understood from images, at equal size $\to$ equal comprehension.}\label{tab:s-glyph}
\resizebox{\columnwidth}{!}{%
\begin{tabular}{@{}lcccc@{}}\toprule
 & & Gini & cheaper & \\
Model & understood & [95\% CI] & than English & most expensive \\
\midrule
Glyph & 5/30 & 0.12 $\to$ 0.28 [0.22, 0.55] & 3 $\to$ 0 & 4.8$\times$ Russian \\
Qwen2.5-VL & 10/30 & 0.11 $\to$ 0.35 [0.28, 0.85] & 5 $\to$ 0 & 6.9$\times$ Hindi (Latin) \\
Qwen3-VL & 11/30 & 0.10 $\to$ 0.32 [0.27, 0.87] & 4 $\to$ 0 & 7.5$\times$ Hindi (Latin) \\
\bottomrule\end{tabular}
}
\end{table}

\section{Glyph complexity and familiarity}
\label{sec:s-complexity}

\paragraph{Complexity measures.}
Perimetric complexity $C$ is the squared perimeter of the ink divided by its area~\cite{pelli2006feature}, measured on
running text rendered at 128\,px/em with only the graphemes of the main script inked, and divided by the number of
graphemes, which approximates the average over single letters used for alphabets; it is also measured on the most frequent grapheme clusters in isolation. The other measures are the
number of ink components and the ink area per grapheme, and the share of the ink's spectral energy above 2, 4
and 8 cycles per em. As \Cref{tab:s-complexity} shows, none predicts the threshold of a script it was not fitted on.

\paragraph{Controlled manipulations.}
Font weight changes complexity within a script while keeping its letters: from Light to Black, the perimetric
complexity of Chinese, Japanese and Korean falls 2.7- to 3.1-fold. Writing the same language in Latin
letters changes the script while keeping the content; \Cref{tab:s-weight,tab:s-pairs} give the results. Japanese
written in kana alone, simpler than the usual mixed text, needs \KanaThetaQA{} and \KanaThetaPO{} times its threshold
for Qwen2.5-VL and PaddleOCR-VL. Shuffling the
graphemes of each word keeps every glyph and the page area and removes the language, with the results in
\Cref{tab:s-shuffle}. Familiarity is a general model's accuracy on the Belebele questions when the passage is given as
text; for the two OCR models, which cannot answer questions, it is the mean of the two general models.

\paragraph{Guesses.}
A failed transcription, with accuracy below 0.3 at a size below the variant's legibility size, counts as a guess when
at least 90\% of its characters belong to the variant's script, it does not loop (fewer than 30\% of its grapheme
8-grams repeat an earlier one), and it is 0.5 to 1.5 times as long as the passage. It counts as the wrong script when
fewer than half of its characters belong to the variant's script, and as degenerate otherwise. Guesses are made of
real words: a median of \GuessWordsQA\% of their words occur in the language's other passages for Qwen2.5-VL and
\GuessWordsQB\% for Qwen3-VL, close to the \GuessWordsRefQA\% and \GuessWordsRefQB\% of the true passages and far
above the \GuessWordsShufQA\% and \GuessWordsShufQB\% of the same outputs with their graphemes shuffled. In scripts
written without spaces, pairs of graphemes stand in for words.

\begin{table*}[!t]\centering\scriptsize
\caption{Glyph complexity does not predict the threshold. $R^2$ of predicting each script's $\ln\theta$ from the other scripts; below zero is worse than their mean.}\label{tab:s-complexity}
\begin{tabular}{@{}lcccc@{}}\toprule
Measure & Qwen2.5-VL & Qwen3-VL & PaddleOCR-VL & DeepSeek-OCR \\
\midrule
perimetric complexity, running text & -0.65 & -0.64 & -0.99 & -0.10 \\
perimetric complexity, clusters alone & -0.74 & -0.71 & -1.15 & -0.11 \\
ink components per grapheme & -0.83 & -0.73 & -1.12 & -0.34 \\
ink area per grapheme & -0.61 & -0.60 & -0.97 & -0.03 \\
ink energy above 2 cycles/em & -0.54 & -0.53 & -0.72 & -0.30 \\
ink energy above 4 cycles/em & -0.69 & -0.60 & -1.00 & -0.14 \\
ink energy above 8 cycles/em & -0.22 & -0.26 & -0.32 & -0.31 \\
\midrule
slope of $\ln\theta$ on $\ln C$ [95\% CI] & -0.09 [-0.44, 0.26] & -0.09 [-0.39, 0.21] & -0.11 [-0.31, 0.10] & 0.16 [-0.07, 0.38] \\
\bottomrule\end{tabular}
\end{table*}

\begin{table}[!htb]\centering\scriptsize
\caption{Font weight leaves thresholds flat. Thresholds (px/em) over the weights of each font.}\label{tab:s-weight}
\begin{tabular}{@{}llccc@{}}\toprule
Model & Variant & weights & $\theta$ range & max/min \\
\midrule
Qwen2.5-VL & Chinese (Simpl.) & 6 & 7.1--7.2 & 1.02 \\
 & Japanese & 6 & 7.2--7.4 & 1.02 \\
 & Korean & 6 & 8.3--8.5 & 1.02 \\
 & English & 5 & 4.8--5.1 & 1.08 \\
PaddleOCR-VL & Chinese (Simpl.) & 6 & 6.9--7.1 & 1.02 \\
 & Japanese & 6 & 8.4--8.6 & 1.02 \\
 & Korean & 6 & 8.6--9.0 & 1.05 \\
 & English & 5 & 6.0--6.2 & 1.03 \\
\bottomrule\end{tabular}
\end{table}

\begin{table}[!htb]\centering\scriptsize
\caption{The same language in its own script and in Latin letters. Every column is the ratio of native to romanized.}\label{tab:s-pairs}
\begin{tabular}{@{}llcccc@{}}\toprule
Model & Pair & $\theta$ & $C$ & $\kappa$ & $\VTP$ \\
\midrule
Qwen2.5-VL & Hindi / Hindi (Latin) & 1.48 & 1.80 & 0.68 & 1.50 \\
Qwen2.5-VL & Nepali / Nepali (Latin) & 1.62 & 1.77 & 0.68 & 1.78 \\
Qwen2.5-VL & Bengali / Bengali (Latin) & 1.59 & 2.14 & 0.79 & 1.97 \\
Qwen2.5-VL & Urdu / Urdu (Latin) & 1.44 & 0.80 & 1.09 & 1.62 \\
Qwen2.5-VL & Arabic / Arabic (Latin) & 1.13 & 0.81 & 1.06 & 1.23 \\
PaddleOCR-VL & Hindi / Hindi (Latin) & 1.57 & 1.80 & 0.68 & 2.02 \\
PaddleOCR-VL & Nepali / Nepali (Latin) & 1.64 & 1.77 & 0.68 & 2.23 \\
PaddleOCR-VL & Urdu / Urdu (Latin) & 1.62 & 0.80 & 1.09 & 4.27 \\
PaddleOCR-VL & Arabic / Arabic (Latin) & 1.36 & 0.81 & 1.06 & 2.85 \\
DeepSeek-OCR & Hindi / Hindi (Latin) & 1.50 & 1.80 & 0.68 & 1.69 \\
DeepSeek-OCR & Bengali / Bengali (Latin) & 1.65 & 2.14 & 0.79 & 2.26 \\
DeepSeek-OCR & Sinhala / Sinhala (Latin) & 2.10 & 2.71 & 0.91 & 4.36 \\
DeepSeek-OCR & Urdu / Urdu (Latin) & 1.20 & 0.80 & 1.09 & 1.82 \\
Qwen3-VL & Hindi / Hindi (Latin) & 1.39 & 1.80 & 0.68 & 1.35 \\
Qwen3-VL & Bengali / Bengali (Latin) & 1.52 & 2.14 & 0.79 & 1.86 \\
Qwen3-VL & Urdu / Urdu (Latin) & 1.60 & 0.80 & 1.09 & 2.64 \\
\bottomrule\end{tabular}
\end{table}

\begin{table}[!htb]\centering\scriptsize
\caption{Familiar text is partly guessed. Thresholds with shuffled graphemes against the original, and the correlation of their rise with familiarity; last rows: the same correlation for the share of fluent guesses among failures.}\label{tab:s-shuffle}
\begin{tabular}{@{}lcccc@{}}\toprule
 & & $\theta$ ratio, & & $\rho$ with \\
Model & $n$ & shuffled/original & rising & familiarity ($p$) \\
\midrule
Qwen2.5-VL & 21 & 1.28 & 90\% & 0.68 (0.00072) \\
Qwen3-VL & 22 & 1.26 & 100\% & 0.80 (7.9e-06) \\
PaddleOCR-VL & 20 & 1.10 & 95\% & 0.56 (0.011) \\
DeepSeek-OCR & 24 & 1.27 & 100\% & 0.38 (0.066) \\
\midrule
Qwen2.5-VL & \multicolumn{3}{l}{guesses among failures below $s_{90}$} & 0.74 \\
Qwen3-VL & \multicolumn{3}{l}{guesses among failures below $s_{90}$} & 0.72 \\
PaddleOCR-VL & \multicolumn{3}{l}{guesses among failures below $s_{90}$} & 0.39 \\
DeepSeek-OCR & \multicolumn{3}{l}{guesses among failures below $s_{90}$} & 0.37 \\
\bottomrule\end{tabular}
\end{table}

\section{Exposure}
\label{sec:s-exposure}

\paragraph{Pages.}
Training pages are paragraphs of Wikipedia in the target language (Georgian, Armenian or English), with no six-word
sequence in common with any test passage, rendered as the test pages are and shown at a size drawn
log-uniformly between 6 and 32\,px/em.

\paragraph{Training.}
Qwen2.5-VL-7B is fine-tuned to transcribe each page, with the instruction used at test time, for one epoch, with
LoRA~\cite{hu2022lora} of rank 16 ($\alpha=32$, dropout 0.05) on the attention and MLP projections of the vision
encoder (\LoraVisParams{}M parameters), of the language model (\LoraLlmParams{}M), or of both (\LoraBothParams{}M),
with AdamW at a learning rate of $10^{-4}$ and gradients accumulated over 8 pages; 1,000 pages take
\KaoneMinutes{} minutes on one GPU. The adapter is merged and the model evaluated exactly as in the audit, on the
audit's passages. \Cref{tab:s-exposure} gives the results for every training set.

\begin{table*}[!t]\centering\scriptsize
\caption{Exposure. Accuracy at 16\,px/em / threshold (px/em) of Qwen2.5-VL after fine-tuning on rendered pages, in italics the accuracy alone where the script is not readable; both parts of the model adapt unless one is named.}\label{tab:s-exposure}
\begin{tabular}{@{}lcccccc@{}}\toprule
Training & Georgian & Armenian & English & Russian & Hindi & Chinese (Simpl.) \\
\midrule
base & \textit{0.23} & \textit{0.15} & 1.00 / 4.9 & 1.00 / 6.2 & 0.92 / 10.8 & 1.00 / 7.1 \\
+125 Georgian & 0.50 / 10.8 & \textit{0.09} & 1.00 / 4.8 & 1.00 / 6.1 & 0.94 / 10.6 & 1.00 / 6.9 \\
+250 Georgian & 0.65 / 11.7 & \textit{0.07} & 1.00 / 4.8 & 1.00 / 6.2 & 0.94 / 10.6 & 1.00 / 7.0 \\
+500 Georgian & 0.85 / 11.1 & \textit{0.01} & 1.00 / 5.1 & 1.00 / 6.3 & 0.93 / 10.7 & 1.00 / 7.0 \\
+1k Georgian & 0.94 / 9.7 & \textit{0.03} & 1.00 / 5.4 & 1.00 / 6.2 & 0.92 / 10.8 & 1.00 / 7.0 \\
+4k Georgian & 0.99 / 7.8 & \textit{0.01} & 1.00 / 5.1 & 1.00 / 6.5 & 0.67 / 15.0 & 1.00 / 7.1 \\
+1k Georgian, vision encoder & 0.90 / 10.8 & \textit{0.01} & 1.00 / 5.0 & 1.00 / 6.2 & 0.91 / 11.1 & 1.00 / 7.0 \\
+1k Georgian, language model & 0.74 / 11.4 & \textit{0.03} & 1.00 / 4.9 & 1.00 / 6.2 & 0.93 / 10.8 & 1.00 / 7.1 \\
+4k English & \textit{0.27} & \textit{0.12} & 1.00 / 4.9 & 1.00 / 6.0 & 0.95 / 10.5 & 1.00 / 7.0 \\
+1k Armenian & \textit{0.00} & 0.91 / 9.6 & 1.00 / 4.8 & 1.00 / 6.3 & 0.91 / 11.2 & 1.00 / 7.0 \\
+1k of each & 0.93 / 9.2 & 0.90 / 9.3 & 1.00 / 5.2 & 1.00 / 6.2 & 0.90 / 11.2 & 1.00 / 7.0 \\
\bottomrule\end{tabular}
\end{table*}

\section{The ideal reader}
\label{sec:s-ideal}

\paragraph{Pages.}
Each variant has its own reader, trained on the 382 passages that no experiment reads (ranks 100 to 481 of our passage
order). Each is rendered three times with its main-script grapheme clusters shuffled, \IdealPages{} pages per variant,
of which 24 are held out. Spaces, digits and punctuation keep their places, and every glyph occurs about as often as in
the language, so the reader sees every glyph of the script next to every kind of neighbor, but no word.

\paragraph{Reader.}
Pages are rendered and downsampled exactly as for the models. The renderer also returns the box of every grapheme
cluster, which gives the lines of a page and the order of the clusters within a line, from left to right. The reader
sees one line at a time, a band of the line's height plus a margin cut from the page at size $s$ and resampled to
24\,px/em, which adds no information. Four convolutional stages (64 to 256 channels) and a two-layer bidirectional LSTM
map the line to grapheme clusters. One network per variant is trained with CTC on all sizes from 1.5 to 12\,px/em at
once, each batch of 48 lines at one size, for 16,000 steps (AdamW, learning rate up to $10^{-3}$; 15 to 30 minutes on
one GPU). As batch normalization sees a single size per batch in training, its statistics are recomputed for each size
from training lines before the reader reads. Accuracy is the models' grapheme accuracy, with the clusters in visual
order so that right-to-left lines need no reordering.

\paragraph{Fits.}
The curves are fitted as the models' are, on the same passages and bootstrap draws, which gives the excess
$r = s_{90}/s^{\ast}_{90}$ paired intervals. At 1.5\,px/em the reader still reads part of some pages, so its guess
rate is fixed at zero; the fitted floors match a model-free reading of the curves within \IdealMfDev\%.

\paragraph{It knows no words.}
A reader that used the language would read natural text better than shuffled text. Over all variants and sizes, its
accuracy on the audit's passages differs from that on the held-out shuffled pages by a median of \IdealNatShufMed{} and
at most \IdealNatShufMax.

\begin{figure}[t]
  \centering
  \includegraphics[width=\columnwidth]{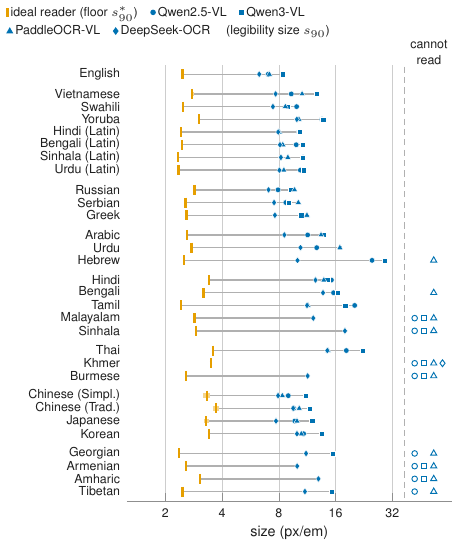}
  \caption{\textbf{Floor and legibility size.} The ideal reader's floor (orange, 95\% interval) and each model's
    legibility size; the grey bar between them is the excess.}
  \label{fig:s-ideal}
\end{figure}

\paragraph{Results.}
\Cref{fig:s-ideal,tab:s-ideal} give the floor of every variant and the excess of every model.
The floors lie between \IdealMin\,px/em (\IdealMinLang) and \IdealMax\,px/em (\IdealMaxLang), and on every variant
the reader reaches an accuracy of at least \IdealCeilMin{} at 12\,px/em. They rise with glyph complexity (Spearman
$\rho = \IdealRhoC$, $p = \IdealPC$, for perimetric complexity), which the models' thresholds do not
($\rho = \IdealModelsRhoC$). No model reads any variant below its floor; the smallest excess is \IdealRMin. The excess
falls with familiarity for Qwen2.5-VL ($\rho = \IdealRhoFamQA$), Qwen3-VL ($\IdealRhoFamQB$) and DeepSeek-OCR
($\IdealRhoFamDS$), less clearly for PaddleOCR-VL ($\IdealRhoFamPO$). Fine-tuned on Georgian pages, Qwen2.5-VL lowers
its excess on Georgian from \IdealGeoROneTwentyFive{} after 125 pages to \IdealGeoRKafour{} after 4,000, against
\IdealREnQA{} on English.

\begin{table*}[!t]\centering\scriptsize
\caption{The ideal reader. Its floor $s^{\ast}_{90}$ (px/em), its accuracy at 12\,px/em, the floor tax $(\kappa/\kappa_{\text{en}})(s^{\ast}_{90}/s^{\ast}_{90,\text{en}})^2$, and the excess of each model. In italics: the accuracy at the largest size of a variant that the model cannot read.}\label{tab:s-ideal}
\begin{tabular}{@{}lccccccc@{}}\toprule
 & \multicolumn{3}{c}{ideal reader} & \multicolumn{4}{c}{excess $r = s_{90}/s^{\ast}_{90}$} \\
Variant & $s^{\ast}_{90}$ [95\% CI] & ceiling & floor tax & Qwen2.5-VL & Qwen3-VL & PaddleOCR-VL & DeepSeek-OCR \\
\midrule
English & 2.5 [2.4, 2.5] & 1.00 & 1.00 & 2.9 & 3.4 & 2.9 & 2.6 \\
Vietnamese & 2.8 [2.7, 2.8] & 1.00 & 1.33 & 3.4 & 4.6 & 3.8 & 2.8 \\
Swahili & 2.5 [2.4, 2.5] & 1.00 & 1.09 & 4.0 & 3.6 & 3.5 & 3.0 \\
Yoruba & 3.0 [3.0, 3.0] & 1.00 & 1.33 & 4.5 & 4.6 & 3.4 & 3.3 \\
Hindi (Latin) & 2.4 [2.4, 2.4] & 1.00 & 1.12 & 4.2 & 4.3 & 3.3 & 3.3 \\
Bengali (Latin) & 2.4 [2.4, 2.5] & 1.00 & 1.11 & 4.0 & 4.4 & 3.4 & 3.3 \\
Sinhala (Latin) & 2.3 [2.3, 2.4] & 1.00 & 1.19 & 4.6 & 4.6 & 3.8 & 3.5 \\
Urdu (Latin) & 2.3 [2.3, 2.4] & 1.00 & 1.12 & 4.4 & 4.6 & 3.6 & 3.4 \\
Russian & 2.9 [2.8, 2.9] & 1.00 & 1.69 & 2.8 & 3.2 & 3.4 & 2.5 \\
Serbian & 2.6 [2.5, 2.6] & 1.00 & 1.18 & 3.4 & 3.5 & 4.0 & 2.9 \\
Greek & 2.6 [2.6, 2.6] & 1.00 & 1.39 & 4.2 & 4.1 & 4.4 & 2.9 \\
Arabic & 2.6 [2.6, 2.6] & 1.00 & 1.36 & 4.4 & 5.3 & 5.1 & 3.3 \\
Urdu & 2.7 [2.7, 2.8] & 1.00 & 1.67 & 4.6 & 6.1 & 6.1 & 3.8 \\
Hebrew & 2.5 [2.5, 2.5] & 1.00 & 0.83 & 9.9 & 11.6 & \multicolumn{1}{c}{\textit{0.00}} & 4.0 \\
Hindi & 3.4 [3.4, 3.5] & 0.99 & 1.52 & 4.5 & 4.2 & 4.1 & 3.7 \\
Bengali & 3.2 [3.2, 3.2] & 0.99 & 1.49 & 4.9 & 5.1 & \multicolumn{1}{c}{\textit{0.00}} & 4.3 \\
Tamil & 2.4 [2.4, 2.5] & 1.00 & 1.35 & 8.3 & 7.4 & 4.7 & 4.7 \\
Malayalam & 2.9 [2.8, 2.9] & 0.98 & 1.71 & \multicolumn{1}{c}{\textit{0.13}} & \multicolumn{1}{c}{\textit{0.06}} & \multicolumn{1}{c}{\textit{0.00}} & 4.3 \\
Sinhala & 2.9 [2.9, 2.9] & 0.99 & 1.67 & \multicolumn{1}{c}{\textit{0.04}} & \multicolumn{1}{c}{\textit{0.00}} & \multicolumn{1}{c}{\textit{0.01}} & 6.2 \\
Thai & 3.6 [3.5, 3.6] & 1.00 & 2.05 & 5.1 & 6.3 & 4.1 & 4.1 \\
Khmer & 3.5 [3.4, 3.5] & 0.99 & 1.92 & \multicolumn{1}{c}{\textit{0.02}} & \multicolumn{1}{c}{\textit{0.00}} & \multicolumn{1}{c}{\textit{0.00}} & \multicolumn{1}{c}{\textit{0.28}} \\
Burmese & 2.6 [2.5, 2.6] & 1.00 & 2.16 & \multicolumn{1}{c}{\textit{0.02}} & \multicolumn{1}{c}{\textit{0.00}} & \multicolumn{1}{c}{\textit{0.00}} & 4.4 \\
Chinese (Simpl.) & 3.3 [3.2, 3.4] & 0.99 & 1.30 & 2.7 & 3.4 & 2.5 & 2.4 \\
Chinese (Trad.) & 3.7 [3.6, 3.9] & 0.98 & 1.58 & 2.6 & 3.1 & 2.8 & 2.6 \\
Japanese & 3.3 [3.2, 3.4] & 0.99 & 1.72 & 2.9 & 3.6 & 3.0 & 2.3 \\
Korean & 3.4 [3.4, 3.5] & 1.00 & 1.59 & 3.2 & 4.0 & 3.1 & 2.9 \\
Georgian & 2.4 [2.3, 2.4] & 1.00 & 1.28 & \multicolumn{1}{c}{\textit{0.18}} & 6.5 & \multicolumn{1}{c}{\textit{0.00}} & 4.7 \\
Armenian & 2.6 [2.6, 2.6] & 1.00 & 1.47 & \multicolumn{1}{c}{\textit{0.13}} & \multicolumn{1}{c}{\textit{0.18}} & \multicolumn{1}{c}{\textit{0.00}} & 3.9 \\
Amharic & 3.1 [3.0, 3.1] & 1.00 & 1.26 & \multicolumn{1}{c}{\textit{0.02}} & \multicolumn{1}{c}{\textit{0.01}} & \multicolumn{1}{c}{\textit{0.00}} & 4.2 \\
Tibetan & 2.5 [2.4, 2.5] & 1.00 & 1.84 & \multicolumn{1}{c}{\textit{0.06}} & 6.2 & \multicolumn{1}{c}{\textit{0.00}} & 4.5 \\
\bottomrule\end{tabular}
\end{table*}

\section{A second token architecture}
\label{sec:s-internvl}

InternVL3.5~\cite{wang2025internvl35} cuts a page into tiles of 448 pixels and encodes each tile into 256 tokens; its
released preprocessing, which we use with at most 12 tiles, adds a reduced copy of the whole page when the page needs
more than one tile. One token thus covers 28$\times$28 pixels, as
in Qwen2.5-VL and PaddleOCR-VL, but the encoder, its training and the way the page is cut differ. We pad each page
with white to whole tiles, so that the model sees it without resampling up to 12 tiles; only 0.3\% of the
pages, all at 48\,px/em, need more. It transcribes the audit's pages with the instruction given to Qwen2.5-VL, and its curves are fitted in
the same way; \Cref{tab:s-scale} lists both models' thresholds and prices.

InternVL3.5 reads \InternRead{} of the 30 variants: the eight in Latin script, Greek, Russian and Serbian, Chinese in
both scripts, Japanese and Korean. Qwen2.5-VL reads all of them and \InternLost{} more: Arabic, Bengali, Hebrew, Hindi,
Tamil, Thai and Urdu in Arabic script. On these pages InternVL3.5 writes fluent text in the right script that is not on
the page, often until the length limit, and even its output cut to the length of the reference reaches an accuracy of
at most \InternTruncMax{} at 32\,px/em.

Over the \InternN{} variants both models read, the thresholds of InternVL3.5 are \InternRatio{} times those of
Qwen2.5-VL, with an interquartile range of \InternRatioLo--\InternRatioHi, although their tokens are equally wide.
Priced by its tiles, the tax takes a coarse form, as it does on the canvases of DeepSeek-OCR. At the English
legibility size every page fits into a single tile, so every language costs the same. At equal legibility, English and
Simplified Chinese still fit into one tile, but \InternThreeN{} of the other \InternOtherN{} readable variants need two
or three tiles and the reduced copy, and cost three or four times as much as English. Since most variants pay the same
premium, the Gini coefficient rises only from \InternGiniEq{} to \InternGiniRel.

\begin{table*}[!t]\centering\scriptsize
\caption{Per-language sizing on fresh passages. The size chosen by three probes (px/em), and the accuracy relative to the ceiling that it and the safe size reach; in italics, the accuracy at 40\,px/em of a language the model cannot read. $\dagger$: script not used to design the rule.}\label{tab:s-sizing}
\begin{tabular}{@{}lccccccccc@{}}\toprule
 & \multicolumn{3}{c}{Qwen2.5-VL} & \multicolumn{3}{c}{PaddleOCR-VL} & \multicolumn{3}{c}{Qwen3-VL} \\
Variant & size & three probes & safe size & size & three probes & safe size & size & three probes & safe size \\
\midrule
English & 7.9 & 0.97 & 1.00 & 7.8 & 0.97 & 1.00 & 9.4 & 0.97 & 1.00 \\
Vietnamese & 11.0 & 0.97 & 1.00 & 10.8 & 0.84 & 1.01 & 13.7 & 0.94 & 1.00 \\
Swahili & 11.3 & 0.96 & 1.00 & 9.9 & 0.97 & 1.00 & 11.7 & 0.96 & 1.00 \\
Yoruba & 13.6 & 0.86 & 0.99 & 11.3 & 0.83 & 0.98 & 14.0 & 0.84 & 0.98 \\
Hindi (Latin) & 11.1 & 0.96 & 1.00 & 9.8 & 0.94 & 1.00 & 11.9 & 0.93 & 1.00 \\
Bengali (Latin) & 11.2 & 0.95 & 1.00 & 10.3 & 0.96 & 0.97 & 12.8 & 0.95 & 1.00 \\
Sinhala (Latin) & 11.7 & 0.95 & 1.00 & 9.9 & 0.97 & 1.00 & 12.1 & 0.93 & 1.00 \\
Urdu (Latin) & 11.9 & 0.95 & 1.00 & 9.9 & 0.98 & 1.00 & 12.0 & 0.92 & 1.00 \\
Russian & 9.8 & 0.95 & 1.00 & 10.6 & 0.97 & 1.00 & 10.6 & 0.94 & 1.00 \\
Serbian & 10.5 & 0.97 & 1.00 & 10.9 & 0.93 & 1.00 & 11.6 & 0.98 & 1.00 \\
Greek & 11.3 & 0.93 & 1.00 & 13.2 & 0.98 & 1.00 & 12.5 & 0.94 & 1.00 \\
Arabic & 13.9 & 0.92 & 0.97 & 13.6 & 0.91 & 0.95 & 17.6 & 0.95 & 0.99 \\
Urdu & 17.8 & 0.84 & 0.91 & 16.2 & 0.78 & 0.80 & 19.4 & 0.94 & 0.93 \\
Hebrew & 25.8 & 0.89 & 0.84 & \multicolumn{3}{c}{\textit{0.00}} & 23.6 & 0.91 & 0.68 \\
Hindi & 17.3 & 0.96 & 0.99 & 16.0 & 0.92 & 0.94 & 16.6 & 0.91 & 0.99 \\
Bengali & 18.3 & 0.97 & 1.00 & \multicolumn{3}{c}{\textit{0.01}} & 18.8 & 0.93 & 0.99 \\
Tamil & 22.3 & 0.97 & 1.00 & 15.0 & 0.96 & 1.01 & 21.0 & 0.94 & 0.98 \\
Thai & 19.6 & 0.92 & 0.98 & 17.2 & 0.95 & 0.94 & 22.7 & 0.93 & 0.96 \\
Chinese (Simpl.) & 11.4 & 0.99 & 1.00 & 9.7 & 0.99 & 1.00 & 13.3 & 0.98 & 1.00 \\
Chinese (Trad.) & 11.9 & 0.98 & 1.00 & 10.6 & 0.92 & 1.00 & 13.6 & 0.98 & 1.00 \\
Japanese & 11.4 & 0.98 & 1.00 & 10.6 & 0.94 & 1.00 & 14.6 & 0.97 & 1.00 \\
Korean & 12.5 & 0.95 & 1.00 & 11.1 & 0.90 & 0.99 & 16.5 & 0.96 & 1.00 \\
Georgian & \multicolumn{3}{c}{\textit{0.16}} & \multicolumn{3}{c}{\textit{0.00}} & 19.7 & 0.93 & 1.00 \\
Tibetan & \multicolumn{3}{c}{\textit{0.08}} & \multicolumn{3}{c}{\textit{0.00}} & 19.3 & 1.02 & 1.04 \\
French & 8.6 & 0.96 & 1.00 & 9.4 & 0.99 & 1.00 & 10.4 & 0.94 & 1.00 \\
German & 8.9 & 0.98 & 1.00 & 10.1 & 1.00 & 0.97 & 10.3 & 0.94 & 1.00 \\
Polish & 9.8 & 0.91 & 1.00 & 10.0 & 0.98 & 1.00 & 11.3 & 0.96 & 1.00 \\
Turkish & 11.6 & 0.96 & 1.00 & 9.7 & 0.96 & 0.99 & 12.2 & 0.93 & 1.00 \\
Hausa & 11.3 & 0.97 & 1.00 & 9.9 & 0.99 & 1.00 & 11.7 & 0.95 & 1.00 \\
Uzbek & 11.9 & 0.96 & 1.00 & 10.1 & 0.98 & 1.02 & 11.7 & 0.93 & 1.00 \\
Nepali (Latin) & 11.2 & 0.97 & 1.03 & 9.9 & 0.98 & 1.00 & 12.1 & 0.89 & 1.00 \\
Arabic (Latin) & 12.2 & 0.96 & 1.00 & 10.0 & 0.97 & 1.00 & 13.1 & 0.95 & 1.00 \\
Kazakh & 12.7 & 0.88 & 1.00 & 14.3 & 0.99 & 1.01 & 12.5 & 0.95 & 1.00 \\
Mongolian & 13.7 & 0.92 & 0.97 & 12.1 & 0.90 & 0.96 & 13.4 & 0.95 & 1.00 \\
Persian & 16.4 & 0.86 & 0.85 & 14.1 & 0.91 & 0.96 & 18.2 & 0.98 & 1.02 \\
Nepali & 19.3 & 0.96 & 0.99 & 17.0 & 0.84 & 0.84 & 19.0 & 0.93 & 0.96 \\
Marathi & 20.0 & 0.95 & 0.98 & 17.7 & 0.88 & 0.86 & 19.3 & 0.92 & 0.97 \\
Punjabi$^\dagger$ & \multicolumn{3}{c}{\textit{0.22}} & \multicolumn{3}{c}{\textit{0.03}} & 21.3 & 0.84 & 0.88 \\
Gujarati$^\dagger$ & 23.2 & 0.93 & 0.95 & \multicolumn{3}{c}{\textit{0.02}} & \multicolumn{3}{c}{\textit{0.31}} \\
Telugu$^\dagger$ & \multicolumn{3}{c}{\textit{0.13}} & 15.9 & 0.88 & 0.90 & \multicolumn{3}{c}{\textit{0.10}} \\
Lao$^\dagger$ & \multicolumn{3}{c}{\textit{0.09}} & \multicolumn{3}{c}{\textit{0.10}} & 22.9 & 0.62 & 0.70 \\
\bottomrule\end{tabular}
\end{table*}

\section{Per-language sizing}
\label{sec:s-sizing}

The three-probe rule reads 20 passages at 40\,px/em, 20 at 10\,px/em, and 20 at 6\,px/em if the second probe
reached half the ceiling, at 16\,px/em otherwise. Each of the two lower probes gives an estimate of the threshold,
$\ln\theta=\ln s-\sigma\Phi^{-1}(x)$, where $x$ is the probe's accuracy relative to the guess rate and the ceiling;
the two are averaged with weights $\phi(\Phi^{-1}(x))$, which favour probes near the threshold. The slope and the
guess rate are fixed per model to values typical of its audit curves: $\sigma=0.26$, 0.25 and 0.15 and $\gamma=0.047$,
0.006 and 0.016 for Qwen2.5-VL, Qwen3-VL and PaddleOCR-VL. The page is rendered at $\theta\exp(\sigma\Phi^{-1}(0.95))$.
The baselines are one size for every language, the English legibility size (6.9, 10.2 and 7.3\,px/em), and one safe
size, the largest legibility size among the readable core variants (24.6, 26.1 and 16.6\,px/em). Constants and baselines
were fixed with the rule from a first fit of the audit curves; the final fits differ little, except for Qwen3-VL, whose
English legibility size is 8.4 and largest legibility size 29.1\,px/em. An English size of 8.4\,px/em would read even
fewer languages well, and a safe size of 29.1\,px/em would cost more. The rule was fixed before the evaluation,
whose 40 passages were used neither for the probes nor for the audit. A language counts as read well when its accuracy
reaches 85\% of its ceiling (\Cref{tab:s-sizing}).

Could a budget the size of English's serve every language? On the passages used to design the rule, we spread the
tokens that the English legibility size spends over the readable variants. Spread to maximize mean accuracy, they bring
\HitalphazeroQA\% of the variants to the target for Qwen2.5-VL and \HitalphazeroPO\% for PaddleOCR-VL. Allocations
that weigh the worst-read variants more, $\alpha$-fair with $\alpha=1$ and 2~\cite{mo2000fair} or max-min, bring none:
the best accuracy that all variants can share is \MaxminLevelQA\% and \MaxminLevelPO\% of their ceilings.

\section{Forgetting}
\label{sec:s-forgetting}

A memory is ten pages, each with one passage followed by a contact line (a fictional name and phone number in the
language's locale). After the last page, the model is asked for the phone number on the page of a given age, and,
separately, the Belebele question about that page's passage. Geometric shrinking renders a page of age $a$ at
$s_0\,0.8^a$. The script-fair schedule renders each language at the size at which its fitted curve predicts the
accuracy that English has at the geometric size. The privacy-first schedule keeps the passage at its script-fair
size and shrinks the contact line by $0.6^a$. \Cref{tab:s-forgetting} gives the half-lives. Burmese and Amharic, which
neither model reads, have no curve and therefore no script-fair or privacy-first schedule.

\begin{table}[!htb]\centering\scriptsize\setlength{\tabcolsep}{3.5pt}
\caption{Forgetting. Rounds until phone-number recall falls below half (``never'': not within nine), and the change in accuracy on the passage from script-fair to privacy-first shrinking.}\label{tab:s-forgetting}
\begin{tabular}{@{}llcccc@{}}\toprule
 & & \multicolumn{3}{c}{phone-number half-life} & passage \\
Model & Variant & geometric & script-fair & privacy-first & change \\
\midrule
Qwen2.5-VL & English & 4.7 & 4.6 & 2.1 & 0.01 \\
 & Hindi (Latin) & 4.2 & 6.8 & 2.0 & 0.00 \\
 & Bengali (Latin) & 4.4 & 6.4 & 2.0 & -0.01 \\
 & Russian & 4.7 & 5.5 & 2.1 & 0.02 \\
 & Arabic & 5.7 & never & 2.1 & -0.03 \\
 & Hindi & 4.4 & 8.0 & 2.0 & -0.04 \\
 & Bengali & 5.1 & 8.1 & 2.0 & -0.04 \\
 & Thai & 5.3 & never & 2.0 & 0.01 \\
 & Chinese (Simpl.) & 5.1 & 6.2 & 2.0 & 0.01 \\
 & Korean & 5.2 & 6.8 & 2.0 & 0.01 \\
Qwen3-VL & English & 4.6 & 4.6 & 2.1 & -0.04 \\
 & Hindi (Latin) & 3.9 & 5.1 & 2.1 & 0.03 \\
 & Bengali (Latin) & 4.0 & 6.0 & 2.0 & -0.01 \\
 & Russian & 4.2 & 5.0 & 2.1 & 0.05 \\
 & Arabic & 4.2 & 6.8 & 2.0 & 0.03 \\
 & Hindi & 4.1 & 7.8 & 2.0 & 0.00 \\
 & Bengali & 4.1 & 8.9 & 2.1 & 0.00 \\
 & Thai & 4.9 & never & 2.1 & 0.01 \\
 & Chinese (Simpl.) & 3.9 & 5.2 & 2.1 & 0.06 \\
 & Korean & 4.3 & 7.1 & 2.0 & 0.02 \\
\bottomrule\end{tabular}
\end{table}

\section{Compute and licenses}
\label{sec:s-compute}

All inference ran on single NVIDIA L40S GPUs (the 32B model on two), in about 41 GPU-hours in total, including
the fine-tuning. Belebele and FLORES-200 are distributed under CC BY-SA 4.0, the training pages come from
Wikipedia (CC BY-SA 4.0), and the Noto fonts are licensed under the SIL Open Font License 1.1. The models are used
under their published licenses.

\end{document}